\documentclass[10pt,twocolumn,letterpaper]{article}
\PassOptionsToPackage{table}{xcolor}

\usepackage[pagenumbers]{cvpr} %

\usepackage{adjustbox}
\usepackage{graphicx}
\usepackage{caption}
\usepackage{subcaption}
\usepackage{printlen}
\usepackage{float}
\usepackage{wrapfig}
\usepackage{multirow}
\usepackage{booktabs}
\usepackage{pifont}
\usepackage{makecell}
\usepackage{nicefrac}
\usepackage{url}
\usepackage{yhmath}
\usepackage{stmaryrd}
\usepackage{verbatim}
\usepackage{amsmath}
\usepackage{algorithm}
\usepackage{algpseudocode}
\usepackage{amsfonts}
\usepackage{microtype}
\usepackage{pgf}
\usepackage{pgfplots}
\usepackage{tabularx}
\usepackage{mathtools}
\usepackage{ifthen}
\usepackage{soul}
\usepackage{tikz}
\usetikzlibrary{angles,quotes,3d,math,arrows.meta,calc,positioning,fit,backgrounds,decorations.pathreplacing,calligraphy,shapes,shapes.multipart}
\usepackage[table]{xcolor}
\usepackage[accsupp]{axessibility}

\definecolor{ourgreen}{RGB}{46, 204, 113}
\definecolor{ourgreenborder}{RGB}{39, 174, 96}
\definecolor{ourblue}{RGB}{52, 152, 219}
\definecolor{ourblueborder}{RGB}{41, 128, 185}
\definecolor{ourorange}{RGB}{230, 126, 34}
\definecolor{ourorangeborder}{RGB}{211, 84, 0}
\definecolor{ourred}{RGB}{231, 76, 60}
\definecolor{ourredborder}{RGB}{192, 57, 43}
\definecolor{ouryellow}{RGB}{241, 196, 15}
\definecolor{ouryellowborder}{RGB}{243, 156, 18}
\definecolor{ourpurple}{RGB}{155, 89, 182}
\definecolor{ourpurpleborder}{RGB}{142, 68, 173}
\definecolor{ourturquoise}{RGB}{26, 188, 156}
\definecolor{ourturquoiseborder}{RGB}{22, 160, 133}
\definecolor{ourturquoise}{RGB}{26, 188, 156}
\definecolor{ourturquoiseborder}{RGB}{22, 160, 133}
\definecolor{ourwhite}{RGB}{236, 240, 241}
\definecolor{ourwhiteborder}{RGB}{189, 195, 199}
\definecolor{ourgray}{RGB}{149, 165, 166}
\definecolor{ourgrayborder}{RGB}{127, 140, 141}

\usepackage[table]{xcolor}

\definecolor{cvprblue}{rgb}{0.21,0.49,0.74}
\usepackage[pagebackref,breaklinks,colorlinks,allcolors=cvprblue]{hyperref}

\def\confName{CVPR}
\def\confYear{2027}

\title{Robust, Then Precise: Making Video Models Great Point Trackers}
\author{
\begin{tabular}{c}
Kolja Bauer$^{1,2}$ \qquad
Bj\"orn Ommer$^{1,2}$\vspace{1mm} \\
{\normalsize $^1$ CompVis @ LMU \qquad $^2$ Munich Center for Machine Learning} \\[1mm]
{\normalsize\href{https://compvis.github.io/vimo-tracker/}{\texttt{compvis.github.io/vimo-tracker}}} \\
\end{tabular}
}

\begin{document}

\twocolumn[{
    \maketitle
    \begin{center}
        \captionsetup{type=figure}{\includegraphics[width=\textwidth]{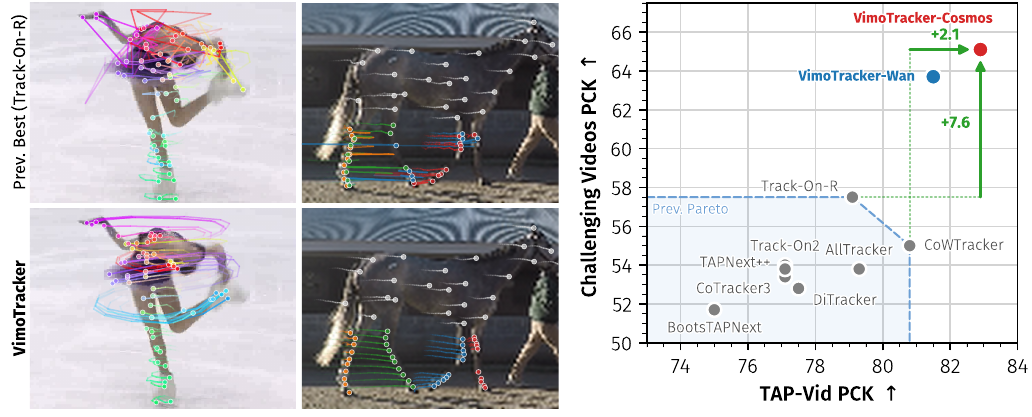}}
        \captionof{figure}{
       \textbf{Our Video-Model Tracker (VimoTracker) unlocks robust and precise tracking of challenging, high-motion videos. }
       Left: VimoTracker (bottom) successfully tracks fast and complex motion and reliably disambiguates the legs of a walking animal, while the best prior tracker (top) fails on both. Right: Our strongest tracker is substantially more accurate than prior trackers across every benchmark, especially on challenging videos.}
        \label{fig:teaser}
    \end{center}

}]

\begin{abstract}

Video models can now generate remarkably complex motion and plausible dynamic scenes, yet such motion remains surprisingly difficult for current trackers. 
Trackers built on video models even lag behind the strongest conventional methods. 
We demonstrate that adapting pretrained video diffusion models to
reason directly about point correspondences exposes their motion
understanding better than using them as feature extractors.
The resulting trackers establish robust global correspondences even
under challenging motion, but lack pixel-level precision.
We leverage this strong coarse localization by decomposing tracking
into global trajectory prediction and lightweight local refinement.
By combining the complementary strengths of video models for robust
global correspondence and conventional tracking components for
precise local matching, we translate coarse localization into fine
spatial precision.
Both stages are trained solely on synthetic videos. We validate our approach with Wan and Cosmos backbones. The resulting Video-Model Tracker (VimoTracker) improves mean PCK over the strongest prior method by 7.6 percentage points on challenging real-world benchmarks and 2.1 points on TAP-Vid, setting a new state of the art in both benchmark groups. 
We distill these capabilities into a student with over 10$\times$
fewer parameters that runs at approximately 80 fps on a single
RTX 4090 and still outperforms every prior tracker in mean PCK across
both groups, significantly advancing the accuracy--throughput Pareto front.

\end{abstract}
    
\section{Introduction}
\label{sec:intro}

\begin{figure}[t]
    \centering
    \includegraphics[width=\linewidth]{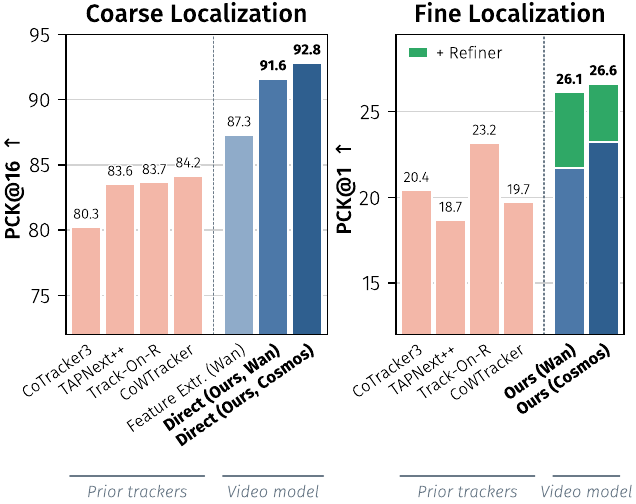}
    \caption{
        \textbf{Video models track robustly but need refinement.}
        Letting the video model itself reason about point correspondences
        exposes its pretrained motion understanding better, yielding stronger coarse
        localization than feature extraction from the same Wan-1.3B backbone
        (left).
        We transfer these gains to fine spatial precision through a
        lightweight local refiner (right, green).
        Direct prediction is shown for both of our backbones, Wan-1.3B and Cosmos-2B.
        Metrics are averaged over the six Challenging datasets.
    }
    \label{fig:motivation}
\end{figure}

Video models now generate realistic videos featuring complex deformations,
object interactions, crowded scenes, and fast
motion~\cite{Veo3,Sora2,wan2025wan,ali2025world}.
Yet following a point through real-world footage exhibiting these challenges
remains surprisingly difficult, with state-of-the-art point trackers still
losing points or jumping to the wrong object part (\cref{fig:teaser}).
Current trackers rely heavily on appearance cues to establish
correspondences~\cite{karaev2025cotracker3,aydemir2026track}.
However, deformation and rotation can drastically change the appearance of a
tracked point, while similar-looking objects or parts, such as the legs of
a walking animal, make appearance ambiguous.
Point trackers that fail in such scenarios undermine downstream applications in biomedical and
behavioral analysis~\cite{pan2025animal,weber2022deep},
trajectory-based modeling of scene
dynamics~\cite{stracke2026learning,zhang2026molmomotion},
and robot control~\cite{wen2023any,bharadhwaj2024track2act}.
Through large-scale generative pretraining on real videos, video models
learn how objects move and change appearance, providing the motion
understanding needed to resolve these correspondence ambiguities.
They have also been successfully adapted to a wide range of perception
tasks~\cite{wang2026video,jiang2025geo4d,zhu2025aether}.
Nevertheless, trackers built on video models still lag behind the strongest
conventional methods~\cite{son2025probing,nam2026emergent,shrivastava2026point}.
Why, then, are video models not already great point trackers?

We demonstrate that adapting video models to reason directly about point
correspondences exposes their motion understanding capabilities better
than using them as feature extractors (\cref{fig:motivation}, left; \cref{tab:backbone_role}).
We condition the pretrained backbone on arbitrary points queried from
any frame and train it to predict their trajectories itself.
We represent the queried points with track tokens that interact globally
with video tokens throughout the pretrained backbone, allowing the
model's motion understanding to guide trajectory prediction.
This distinction also matters when tracking videos longer than the
model's temporal context.
As the original query frame leaves the processing window, the tracker
must preserve the point's identity while handling imperfect predictions
carried forward from earlier windows.
We condition the backbone on appearance anchors that retain a visual
reference of each query, together with predictions from preceding windows.
Training on imperfect histories lets the video model itself learn to
use these references and recover from past errors, rather than leaving
this continuation entirely to an external tracking head.

The adapted video model achieves remarkably strong coarse localization
on challenging real-world videos (\cref{fig:motivation}, left).
However, its gains in coarse localization do not fully carry over to
pixel-level precision (\cref{fig:motivation}, right).
We exploit this headroom by decomposing tracking into robust global
trajectory prediction and precise local refinement.
A lightweight refiner built from conventional tracking components
uses high-resolution feature matching to correct the coarse predictions,
translating the video model's robustness into fine spatial precision.
Both stages are trained solely on synthetic videos.

We demonstrate our approach on Wan and Cosmos backbones, with the strongest tracker
outperforming every prior method in average PCK on each of ten datasets
(\cref{tab:tracker_comparison}).
It improves mean PCK over the strongest prior tracker by 7.6 percentage
points across six challenging datasets, including a gain of 17.0 points
on Horse10, and by 2.1 points on TAP-Vid.
We further distill these capabilities into a 195M-parameter TAPNext++
tracker~\cite{jung2026tapnext++} by fine-tuning it on real videos with
pseudo-labels from our model.
Running at approximately 80 frames per second on an RTX 4090 GPU, the student
outperforms every prior tracker in mean PCK in both benchmark groups,
substantially advancing the accuracy--throughput Pareto front (\cref{fig:throughput}).

\noindent Our main contributions are as follows:
\begin{itemize}
    \item We demonstrate that video models expose their pretrained
    motion understanding better when reasoning directly about point correspondences rather than
    serving as feature extractors.

    \item We decompose tracking into robust global trajectory prediction
    and lightweight local refinement, converting the video model's strong
    coarse localization into precise point tracks.

    \item We validate our approach on two video backbones and establish
    a new state of the art in PCK and AJ across all ten benchmarks, with
    particularly large gains on challenging real-world videos.

    \item We distill our tracker into a student with over
    $10\times$ fewer parameters and approximately $6\times$ the throughput that still outperforms all prior trackers,
    significantly advancing the accuracy--throughput Pareto front.
\end{itemize}

\section{Related Work}
\label{sec:related}

\paragraph{Point Tracking.} 2D point tracking, also referred to as the \textit{tracking any point} (TAP) problem, has a long history in computer vision~\cite{sand2008particle, doersch2022tap, harley2022particle}. Point trackers are primarily trained on synthetic data, where we can obtain perfect annotations at scale~\cite{greff2022kubric, zheng2023pointodyssey}. Closing the sim-to-real gap is therefore a central challenge. The dominant approach is to bootstrap pseudo-labels on real-world videos by self-training, where a teacher that sees the clean video supervises a student that sees an augmented version of it~\cite{doersch2024bootstap}, or by using an ensemble of teachers for pseudo-labeling, either selecting one at random~\cite{karaev2025cotracker3} or through a learned ranking of hypotheses~\cite{aydemir2026real}. Orthogonal to these bootstrapping approaches, we directly target stronger sim-to-real transfer by repurposing a video diffusion model pretrained on web-scale real-world videos. Our tracker can nonetheless serve as the teacher in such bootstrapping setups, transferring its gains to faster students (\cref{sec:method_distill}).

On the architecture side there are two main groups of trackers: cost-volume based iterative refinement~\cite{karaev2025cotracker3, harley2025alltracker, tesfaldet2025generative} and direct prediction~\cite{zholus2025tapnext, jung2026tapnext++}. Cost volumes provide a strong inductive bias for feature matching, which speeds up training~\cite{harley2025alltracker}, while iterative refinement produces temporally smooth tracks~\cite{harley2022particle, doersch2023tapir, cho2024local}. However, local appearance alone cannot disambiguate repeated objects and textures, a major failure mode of these trackers on real-world videos~\cite{demler2026tracker}. CoWTracker~\cite{lai2026cowtracker} keeps the iterative refinement but replaces the expensive cost volume with feature warping. Direct prediction models, in contrast, forgo such tracking-specific inductive biases altogether in favor of general-purpose architectures, which are simpler and more scalable, at the cost of a greater reliance on training data~\cite{zholus2025tapnext, jung2026tapnext++}. 
TAPIR~\cite{doersch2023tapir} combines per-frame global matching with temporal refinement based on local correlations.
Our decomposition uses joint trajectory prediction by a pretrained video model for robust global localization, followed by conventional local refinement for spatial precision (\cref{sec:method_video,sec:method_refiner}).

Orthogonal to the architecture, a recent line of work leverages pretrained backbones for point tracking, using features of self-supervised image models~\cite{tumanyan2024dino, aydemir2026track, kim2025exploring} such as DINOv2~\cite{oquab2023dinov2} and DINOv3~\cite{simeoni2025dinov3}, of self-supervised video models~\cite{zhang2026efficiently, badki2026l4p} such as VideoMAE~v2~\cite{wang2023videomae}, of 3D reconstruction models~\cite{lai2026cowtracker} such as VGGT~\cite{wang2025vggt}, and of video diffusion models~\cite{son2025probing} such as CogVideoX~\cite{yang2024cogvideox}. These works use the pretrained model as an encoder whose features a separate tracking head or query decoder reads out, whereas we repurpose the video model as the tracker itself.

\paragraph{Repurposing Diffusion Models.}
Diffusion models pretrained for generation have been successfully adapted to diverse downstream vision tasks~\cite{zhao2023unleashing, saxena2023surprising, stracke2025cleandift}.
Fine-tuning image diffusion models solely on synthetic data enables strong real-world transfer across monocular depth estimation~\cite{ke2024repurposing, gui2025depthfm}, surface normals~\cite{he2025lotus, ye2024stablenormal, fu2024geowizard}, and intrinsic image decomposition~\cite{ke2025marigold}.
Video diffusion models have recently made remarkable progress~\cite{Veo3, Sora2, wan2025wan, ali2025world}.
Their perception capabilities have been explored both zero-shot~\cite{wiedemer2025video} and through fine-tuning on synthetic data for 4D reconstruction~\cite{jiang2025geo4d, zhu2025aether}.
GenCeption~\cite{wang2026video} extends this direction to a perception generalist covering dense and sparse prediction through fine-tuning primarily on synthetic data.
For sparse outputs, such as a fixed set of semantic keypoints, it uses learnable per-frame tokens.
We similarly decode predictions from dedicated tokens, but condition them on arbitrary query points and preserve query identity across long videos (\cref{sec:method_video}).

For point tracking, video diffusion models have been used zero-shot through counterfactual inpainting~\cite{shrivastava2026point} or correspondences emerging in attention~\cite{nam2026emergent,yuan2025denoise}, but those approaches remain far behind supervised trackers.
Moaw~\cite{zhang2026moaw} adapts a video diffusion U-Net to generate dense 3D trajectories anchored to the first frame, primarily for motion transfer.
TrackCraft3R~\cite{nam2026trackcraft3r} uses reference-anchored track
latents within a video diffusion transformer to predict dense
first-frame 3D trajectories and visibility in a single forward pass,
conditioned on externally estimated geometry.
Our tracker follows arbitrary query points from any frame using RGB
alone, with appearance anchors and prediction history preserving query
identity across windows.
Concurrent Gen4P~\cite{xia2026gen4p} uses a video diffusion encoder and a separate cross-attention decoder to read out 3D tracks, depth and camera poses.
Most directly related, DiTracker~\cite{son2025probing} finds video
diffusion features robust to challenging motion but limited in spatial
precision. It fuses their matching costs with high-resolution ResNet costs for
a CoTracker3-style tracking head~\cite{karaev2025cotracker3}.
Our query-conditioned track tokens instead interact with video tokens
throughout the pretrained backbone, letting the video model itself
predict global correspondences using its motion understanding.
The backbone also processes appearance anchors and predicted history,
learning to preserve query identity and recover from past errors
across windows.
A lightweight local refiner then corrects the remaining spatial errors.

\section{Method}
\label{sec:method}

\begin{figure*}
    \centering
    \includegraphics[width=\textwidth]{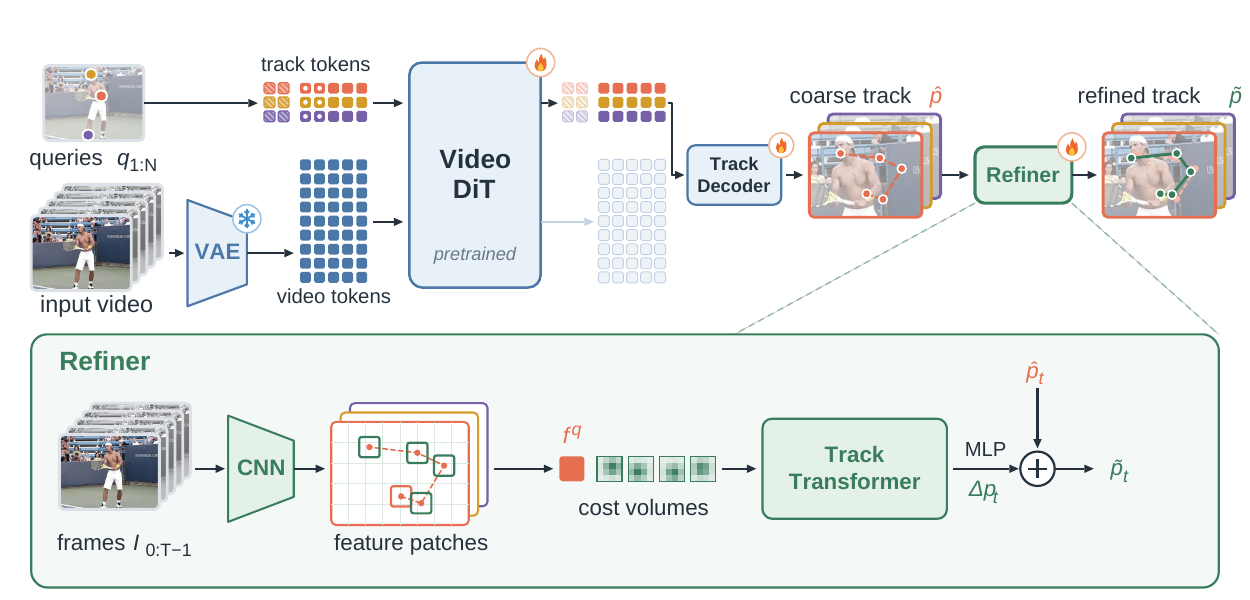}\par
    \caption{
        \textbf{VimoTracker overview.}
        VimoTracker decomposes point tracking into robust global trajectory prediction
        and precise local refinement.
        A pretrained video diffusion model predicts trajectories directly
        by jointly processing video and query-conditioned track tokens.
        To track long videos, we use overlapping inference windows.
        Appearance anchors (hatched tokens) retain query identity across
        windows, while predictions from the preceding window's overlap
        (white-centered tokens) provide further context.
        A lightweight refiner built from conventional tracking components
        translates the video model's coarse localization gains into fine
        spatial precision through high-resolution feature matching.
    }

    \label{fig:wantracker_model}
\end{figure*}

We adapt a pretrained video diffusion model to reason directly about point
correspondences, allowing its rich motion understanding to guide trajectory
prediction (\cref{sec:method_video}).
Query-conditioned track tokens interact with video tokens throughout the
backbone.
To handle videos of arbitrary length, we condition the backbone on
appearance anchors and predictions from preceding windows, and train it
on rollouts with corrupted histories to preserve query identity and
recover from past errors.
We decompose tracking into global trajectory prediction and lightweight
local refinement to transfer the video model's gains in coarse
localization to fine spatial precision
(\cref{fig:wantracker_model,sec:method_refiner}).
We distill the resulting tracker's capabilities into a smaller and faster
model (\cref{sec:method_distill}).

\subsection{Problem Definition}
\label{sec:method_problem}

Given $T$ frames $I_{0:T-1}$ and $N$ queries $\mathbf{q}_i = (t^q_i, \mathbf{p}^q_i)$, each a pixel location $\mathbf{p}^q_i = (x^q_i, y^q_i)$ in frame $t^q_i$, a tracker predicts for every query and every later frame $t \geq t^q_i$ the position $\hat{\mathbf{p}}_{i,t}$ of the queried point and its visibility $\hat{v}_{i,t}$:
\begin{equation}
    F_\theta : \bigl(\underbrace{I_{0:T-1}}_{\text{video}},\, \underbrace{\mathbf{q}_{1:N}}_{\text{queries}}\bigr) \mapsto \underbrace{\bigl\{(\hat{\mathbf{p}}, \hat{v})_{i,\, t^q_i:T-1}\bigr\}_{i=1}^{N}}_{\text{tracks}}.
\end{equation}
Ground-truth positions and visibilities are $\mathbf{p}_{i,t} \in \mathbb{R}^2$ and $v_{i,t} \in \{0, 1\}$.
As in the query-first protocol of TAP-Vid~\cite{doersch2022tap}, we track forward in time; backward tracks can be obtained by applying the tracker to the time-reversed video.

\subsection{Repurposing the Video Model}
\label{sec:method_video}

We start from a pretrained latent video diffusion transformer (DiT). 
Rather than using it as a feature extractor for a separate tracking head~\cite{son2025probing}, we let it predict tracks directly: we append track tokens to its latent input and fine-tune all weights except those of the VAE.

\paragraph{Query conditioning.}
Each query is represented by $T$ track tokens, one per frame, so tracks are predicted at the full frame rate.
All tokens of query $i$ share the value $\mathrm{tok}(i, t) = \mathrm{MLP}\bigl(\gamma(\mathbf{q}_i)\bigr)$ with random Fourier features $\gamma$~\cite{tancik2020fourier}, and differ only in their positional encoding.
After VAE compression and patchification, each video token covers $s_s \times s_s$ pixels across $s_t$ frames.
We give each track token the positional encoding that the backbone assigns to a video token at the query location in frame $t$,
\begin{equation}
    \mathrm{PE}(i, t) = \mathrm{PE}_{\text{video}}\bigl(\underbrace{t / s_t}_{\text{time}},\, \underbrace{y^q_i / s_s,\, x^q_i / s_s}_{\text{query position}}\bigr),
\end{equation}
where $\mathrm{PE}_{\text{video}}(\tau, h, w)$ encodes the latent-grid position $(\tau, h, w)$, evaluated at fractional coordinates.
This anchors a track's identity at its query position and encodes time by the frame index~\cite{stracke2026learning}. For the backbones we use, $\mathrm{PE}_{\text{video}}$ is a 3D rotary embedding (RoPE)~\cite{su2024roformer}.
Track tokens thus share the coordinate frame of the video tokens: spatially, they sit at the video token containing the query; temporally, between the latent frames that cover frame $t$.

\paragraph{Direct prediction.}
Video and track tokens are processed with full self-attention in every DiT block, so each track token can search the entire video, and tracks can inform each other.
An MLP head predicts from each track token an offset $\Delta\hat{\mathbf{p}}_{i,t}$, giving $\hat{\mathbf{p}}_{i,t} = \mathbf{p}^q_i + \Delta\hat{\mathbf{p}}_{i,t}$, and the visibility probability $\hat{v}_{i,t}$.
We repurpose the video model as a single-step regressor, not a generative model: the video latents are noise-free, the diffusion timestep is fixed, and all tracks are predicted in one forward pass.
We opt for simplicity and train on synthetic videos with an L1 loss on point positions and a binary cross-entropy loss on visibility (\cref{subsec:training_objective}).

\begin{table*}[!t]
    \centering
    \caption{
        \textbf{Point tracking accuracy.}
        Average PCK ($\delta^x_{\mathrm{avg}}$) on six challenging datasets
        and the four TAP-Vid datasets.
        \Cref{tab:tracker_comparison_full} reports OA and AJ;
        \cref{sec:full_results} details the evaluation protocols. Our models run windowed
        inference (61-frame windows, 21-frame overlap) on clips of any length. Total parameters include trainable and
        frozen parameters, including VAEs and adapters, rounded up to whole millions. $^\ddagger$Windowed CoWTracker: the full model runs out of memory on the 600-frame CroHD, the long RoboTAP clips, and the long TigDog shots.
    }
    \label{tab:tracker_comparison}
    \setlength{\tabcolsep}{2.2pt}
    \begin{tabular}{lc cccccc>{\columncolor{gray!12}}c cccc>{\columncolor{gray!12}}c}
    \toprule
    & \#params & \multicolumn{7}{c}{Challenging} & \multicolumn{5}{c}{TAP-Vid} \\
    \cmidrule(lr){3-9}\cmidrule(lr){10-14}
    Tracker & (M) & CroHD & DAVIS-C & Horse10 & ITTO & Penn & TigDog & Avg & DAVIS & Kin. & RGB-S & Robo. & Avg \\
    \midrule
    BootsTAPNext & 195 & 36.1 & 70.2 & 49.6 & 49.2 & 57.1 & 48.1 & 51.7 & 79.5 & 66.8 & 78.5 & 75.1 & 75.0 \\
    TAPNext++ & 195 & 44.1 & 66.6 & 52.6 & 52.6 & 58.2 & 50.0 & 54.0 & 79.9 & 68.4 & 84.8 & 75.1 & 77.1 \\
    CoTracker3 (wind.) & 26 & 45.5 & 70.7 & 49.8 & 52.6 & 55.7 & 46.3 & 53.4 & 78.0 & 68.5 & 82.9 & 78.9 & 77.1 \\
    Track-On2 & 53 & 48.6 & 69.3 & 48.6 & 54.0 & 55.0 & 47.5 & 53.8 & 79.8 & 68.8 & 80.2 & 79.7 & 77.1 \\
    Track-On-R & 53 & 55.4 & 72.5 & 53.2 & 56.6 & 56.8 & 50.4 & 57.5 & 80.1 & 71.0 & 82.6 & \underline{82.6} & 79.1 \\
    AllTracker & 17 & 44.2 & 67.3 & 50.1 & 56.0 & 56.6 & 48.8 & 53.8 & 76.9 & 69.4 & 90.1 & 80.9 & 79.3 \\
    CoWTracker & 975 & 42.9$^\ddagger$ & 71.9 & 51.6 & 55.1 & 57.3 & 51.1$^\ddagger$ & 55.0 & 78.6 & 70.1 & \underline{93.3} & 81.2$^\ddagger$ & 80.8 \\
    DiTracker & 1,969 & 43.5 & 71.0 & 45.2 & 54.5 & 57.5 & 45.2 & 52.8 & 77.7 & 67.6 & 86.4 & 78.2 & 77.5 \\
    \midrule
    VimoTracker-Wan & 1,664 & \underline{66.3} & \underline{73.9} & \underline{67.5} & \underline{57.2} & \underline{59.7} & \underline{57.4} & \underline{63.7} & \underline{80.5} & \underline{71.4} & 93.0 & 81.0 & \underline{81.5} \\
    VimoTracker-Cosmos & 2,371 & \textbf{68.3} & \textbf{74.6} & \textbf{70.2} & \textbf{58.8} & \textbf{59.9} & \textbf{58.5} & \textbf{65.1} & \textbf{81.1} & \textbf{72.4} & \textbf{95.1} & \textbf{82.8} & \textbf{82.9} \\
    \multicolumn{2}{l}{\makebox[0pt][l]{\footnotesize\color[RGB]{30,120,60}\quad vs.\ best prior method}} & \makebox[0pt]{\footnotesize {\color[RGB]{30,120,60}$\scriptscriptstyle\blacktriangle$+12.9}} & \makebox[0pt]{\footnotesize {\color[RGB]{30,120,60}$\scriptscriptstyle\blacktriangle$+2.1}} & \makebox[0pt]{\footnotesize {\color[RGB]{30,120,60}$\scriptscriptstyle\blacktriangle$+17.0}} & \makebox[0pt]{\footnotesize {\color[RGB]{30,120,60}$\scriptscriptstyle\blacktriangle$+2.2}} & \makebox[0pt]{\footnotesize {\color[RGB]{30,120,60}$\scriptscriptstyle\blacktriangle$+1.7}} & \makebox[0pt]{\footnotesize {\color[RGB]{30,120,60}$\scriptscriptstyle\blacktriangle$+7.4}} & \makebox[0pt]{\footnotesize {\color[RGB]{30,120,60}\textbf{$\scriptscriptstyle\blacktriangle$+7.6}}} & \makebox[0pt]{\footnotesize {\color[RGB]{30,120,60}$\scriptscriptstyle\blacktriangle$+1.0}} & \makebox[0pt]{\footnotesize {\color[RGB]{30,120,60}$\scriptscriptstyle\blacktriangle$+1.4}} & \makebox[0pt]{\footnotesize {\color[RGB]{30,120,60}$\scriptscriptstyle\blacktriangle$+1.8}} & \makebox[0pt]{\footnotesize {\color[RGB]{30,120,60}$\scriptscriptstyle\blacktriangle$+0.2}} & \makebox[0pt]{\footnotesize {\color[RGB]{30,120,60}\textbf{$\scriptscriptstyle\blacktriangle$+2.1}}} \\
    \bottomrule
    \end{tabular}

\end{table*}

\paragraph{Long sequences.}
Since attention cost grows quadratically with video length, we track long videos in overlapping windows of $L$ frames with stride $S$. Window $w$ covers frames $\mathcal{W}_w = {wS : wS + L - 1}$.
The key difficulty is to keep each query's identity once its query frame has left the window, especially through occlusions.
We condition every window on two complementary signals, the predictions of its predecessor in their overlap and an appearance anchor of every query,
\begin{equation}
    (\hat{\mathbf{p}}, \hat{v})_{\mathcal{W}_w} = F_\theta\bigl(I_{\mathcal{W}_w}, \mathbf{q}_{1:N}, \underbrace{\mathbf{a}_{1:N}}_{\mathclap{\text{anchors}}}, \underbrace{(\hat{\mathbf{p}}, \hat{v})_{\mathcal{W}_{w-1} \cap \mathcal{W}_w}}_{\text{history}}\bigr),
\end{equation}
where $(\hat{\mathbf{p}}, \hat{v})_{\mathcal{W}_w}$ are the predictions of all queries in window $w$, and the history those in the $L - S$ frames it shares with its predecessor.
The history carries each track across the window boundary: in the overlap, track tokens additionally embed the previous predictions, and offsets are predicted relative to them rather than the query position.
It carries no appearance, however, so a point that stays occluded throughout the overlap, or whose history has drifted, cannot be re-identified from it.
An appearance anchor closes this gap.
We VAE-encode all frames containing a query individually to obtain an expressive representation of the query without temporal compression, and crop the resulting latents around the query, $\mathbf{a}_i = \mathrm{VAE}(I_{t^q_i})[\mathbf{p}^q_i]$, where $X[\mathbf{p}]$ denotes the crop of $X$ around $\mathbf{p}$.
We embed the crop with the DiT's own patch embedding, so that the anchor tokens live in the same space as the video tokens, and keep their positional encoding at the query frame.
They accompany the query's track tokens in every window, so the model sees the query's appearance as if the query frame were still part of the window (\cref{subsec:long_video_details}).
We train on rollouts over consecutive windows, conditioning each window on the model's own predictions.
We randomly corrupt this history and drop it for some tracks (history dropout), so that the model learns both to recover from erroneous history and to fall back on the anchor in case of long occlusions.
We ablate history corruption and dropout in \cref{sec:history_ablation}.

\subsection{Local Refinement}
\label{sec:method_refiner}

The refiner $R_\phi$ corrects the coarse tracks $\hat{\mathbf{p}}_{i,t}$ within a small search window around each estimate.
Since the video backbone has already resolved the global localization, the refiner can afford to densely search for the refined match at a high resolution.
To achieve high spatial accuracy, we incorporate established inductive biases from the conventional tracking literature by combining a feature pyramid~\cite{harley2022particle}, cost volumes~\cite{cho2024local, karaev2025cotracker3} and iterative updates~\cite{karaev2025cotracker3, lai2026cowtracker}.
A CNN $E$ extracts a feature pyramid of every frame, from which we sample patches $E(I_t)[\mathbf{p}]$ bilinearly at every level.
Each track is represented by its query patch $\mathbf{f}^q_i = E(I_{t^q_i})[\mathbf{p}^q_i]$ and, in every frame, a target patch around the current estimate, $\mathbf{f}^{(k)}_{i,t} = E(I_t)[\tilde{\mathbf{p}}^{(k)}_{i,t}]$, starting from $\tilde{\mathbf{p}}^{(0)}_{i,t} = \hat{\mathbf{p}}_{i,t}$.
At every level, a 4D cost volume $C^{(k)}_{i,t}$ holds the cosine similarities between all pairs of locations in $\mathbf{f}^q_i$ and $\mathbf{f}^{(k)}_{i,t}$.
A transformer takes the query patch and the cost volumes of a track in all frames as tokens and predicts position updates, which we apply $K$ times,
\begin{equation}
    \tilde{\mathbf{p}}^{(k+1)}_{i,t} = \tilde{\mathbf{p}}^{(k)}_{i,t} + R_\phi\bigl(\mathbf{f}^q_i,\, C^{(k)}_{i,\,0:T-1}\bigr)_t.
\end{equation}
The refined tracks $\tilde{\mathbf{p}}^{(K)}_{i,t}$ are the final output of our tracker.
Unlike the video model, which processes all tracks jointly, the refiner treats each track independently and attends only along time. Each track thus attends over only one token per frame, which lets us refine the full sequence in a single pass, even for videos of more than 1,000 frames.
We encode each frame by its offset from the query frame with RoPE~\cite{su2024roformer}, so attention depends only on temporal distances.
Trained on a mixture of sequence lengths, the refiner generalizes beyond the lengths seen in training.
It updates positions only, visibilities are taken from the video model.
We train the refiner on synthetic videos only. To expose the refiner to the errors it will encounter at inference, we train it on a mixture of video-model predictions and ground-truth tracks perturbed with synthetic noise, including offsets, jitter, and drift (\cref{subsec:refiner_training}).

\subsection{Distillation into Fast Trackers}
\label{sec:method_distill}

Video models keep improving, but they also keep growing, and so do our trackers built on them.
To make our gains available in compute-constrained and real-time settings, we distill our strongest video-model tracker into a fast conventional tracker by fine-tuning it on real videos with pseudo-labels from our model as a teacher, as is common for closing the sim-to-real gap~\cite{aydemir2026real, doersch2024bootstap, karaev2025cotracker3}.
Prior work obtains these pseudo-labels from the student itself or from an ensemble of existing trackers, so they are limited to what these trackers can track.
We instead use our tracker as the single teacher, so the student inherits the robustness of the video model on real videos.
Since our tracker handles videos of any length, we label and fine-tune on long clips, such that the student's long-horizon tracking also improves (\cref{subsec:distillation_details}).

\section{Experiments}
\label{sec:exps}

We instantiate our method with two video backbones and a lightweight local refiner
(\cref{subsec:exp_setup}).
We benchmark the resulting trackers against prior methods and show
how distillation transfers their gains to a fast student
(\cref{subsec:exp_main_results}), before analyzing the contributions
of our adaptation, refinement, and distillation choices
(\cref{subsec:exp_analysis}).

\subsection{Experimental Setup}
\label{subsec:exp_setup}

\paragraph{Models and training.}
We adapt Wan2.1-1.3B~\cite{wan2025wan} and
Cosmos2.5-Predict-2B~\cite{ali2025world} on
Kubric~\cite{greff2022kubric} and
Point Odyssey~\cite{zheng2023pointodyssey}.
We train for 20k steps at 256p with global batch size 64,
followed by 20k steps at 480p with global batch size 128.
Each appearance anchor comprises a $4 \times 4$ grid of
tokens and an additional query-centered token.
We train a separate refiner for each model for
20k steps, using a combination of its own coarse predictions
and synthetically perturbed ground-truth tracks.
The local refiner uses a two-level feature pyramid and
two refinement updates.
Both stages are trained solely on synthetic videos.
For distillation, we fine-tune TAPNext++ on real videos
with pseudo-labels from our strongest tracker, mixed
with synthetic videos with ground-truth tracks,
following Track-On-R~\cite{aydemir2026real}.
Full training and inference details are provided
in~\cref{sec:impl_details}.

\paragraph{Evaluation.}
We evaluate on ten datasets in two groups.
The TAP-Vid group comprises DAVIS, Kinetics, and
RGB-Stacking~\cite{doersch2022tap}, together with
RoboTAP~\cite{vecerik2024robotap}.
To assess robustness beyond this suite, we build on evaluations
in recent tracking work~\cite{harley2025alltracker,son2025probing}
and extend coverage of articulated motion with human and animal
keypoint datasets.
The resulting challenging group comprises
CroHD~\cite{sundararaman2021tracking},
DAVIS corrupted~\cite{hendrycks2019benchmarking,son2025probing},
Horse10~\cite{mathis2021pretraining},
ITTO-MOSE~\cite{demler2026tracker},
Penn Action~\cite{zhang2013actemes}, and
TigDog~\cite{del2014recovering,del2015articulated},
covering crowded scenes, articulated motion, occlusions,
and visual corruptions.
Additional evaluations on egocentric videos, animal keypoints,
and deformable objects are reported
in~\cref{tab:additional_datasets}.
We report average PCK ($\delta^x_{\mathrm{avg}}$)
and its mean across datasets within each group.
All trackers receive the same source frames, benchmark queries,
and clip lengths; detailed evaluation protocols are provided
in~\cref{sec:full_results}.
We measure end-to-end throughput on a single H200 GPU
(\cref{subsec:throughput_details}).

\subsection{Main Results}
\label{subsec:exp_main_results}

\begin{figure*}[t]
    \centering
    \includegraphics[width=\textwidth]{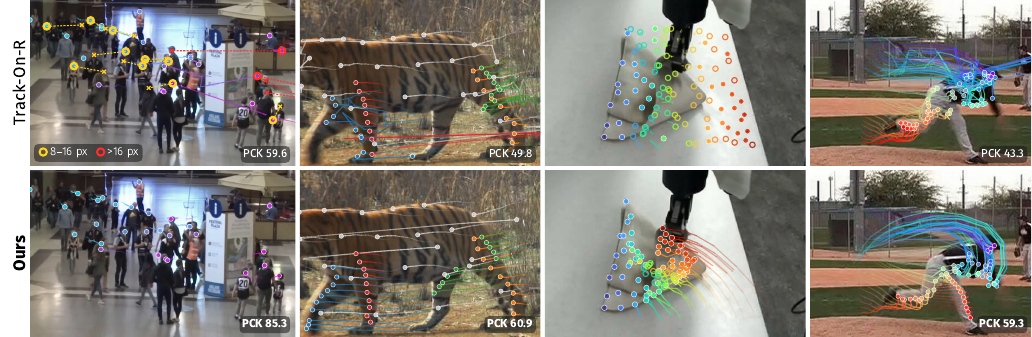}\par
    \caption{
        \textbf{Robust tracking through crowds, articulated
        motion, and deformation.}
        Track-On-R (top), the strongest prior tracker on the
        challenging group, drifts from heads in
        CroHD~\cite{sundararaman2021tracking},
        confuses legs in
        TigDog~\cite{del2014recovering,del2015articulated},
        leaves points on the countertop as a robot folds a
        cloth in DROID~\cite{khazatsky2024droid},
        and loses the throwing arm of a baseball pitcher
        in Penn Action~\cite{zhang2013actemes}.
        Our tracker (bottom) more reliably maintains point
        identity on the same individuals, body parts,
        and material surfaces.
        Badges report per-video PCK where ground truth
        is available; in the robot panel, hollow circles
        mark points predicted as occluded.
    }

    \label{fig:qualitative_main}
\end{figure*}

\Cref{tab:tracker_comparison} compares our trackers with prior methods on all ten datasets.
Both Wan and Cosmos with local refinement outperform every prior tracker in mean PCK, AJ, and OA in both benchmark groups.
Refinement improves both backbones in both groups, complementing the video models' robust global localization with more precise local matching (\cref{fig:motivation,tab:tracker_comparison_full}; per-threshold PCK of all trackers in \cref{tab:pck_thresholds}).
Our strongest configuration, Cosmos with local refinement, achieves the best PCK and AJ among all prior methods across our benchmark suite (\cref{tab:tracker_comparison_full}).
It improves mean PCK over the strongest prior tracker by 7.6 percentage points across the six challenging datasets, with a gain of 17.0 points on Horse10, and by 2.1 points across the four TAP-Vid datasets.
These gains also extend to long videos: CroHD evaluates crowded sequences of up to 600 frames and shows one of our largest improvements.
The qualitative comparison in~\cref{fig:qualitative_main} shows how our tracker maintains point identity in crowded scenes, follows the same leg through articulated motion, and stays on the queried surface as objects deform, where the strongest baseline drifts or switches to other individuals, object parts, or surfaces.
Additional qualitative results and a discussion of limitations
are provided in~\cref{sec:qual_samples,sec:limitations}.

\begin{figure}[!htbp]
    \centering
    \includegraphics[width=\linewidth]{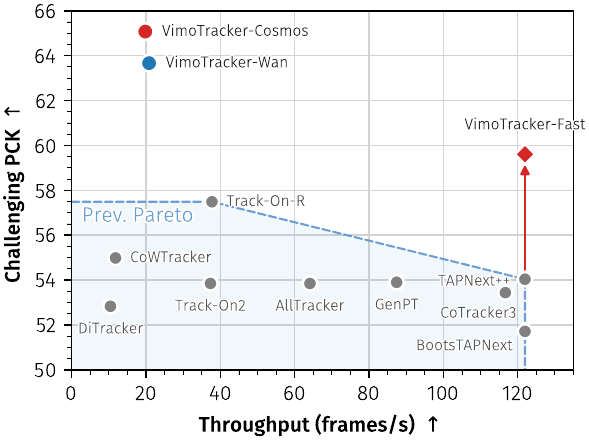}\par
    \caption{
    \textbf{Advancing the accuracy--throughput Pareto front.}
    We distill VimoTracker into VimoTracker-Fast, a TAPNext++ student
    with over $10\times$ fewer parameters and approximately
    $6\times$ faster inference, while retaining accuracy above
    every prior tracker.
    We note that our video-model trackers achieve practical throughput despite their large parameter
    counts, due to using a single backbone forward pass per window and query chunk.
    Accuracy is mean PCK on the Challenging group, throughput is mean fps per dataset, measured end to end on an H200 GPU
    (\cref{subsec:throughput_details}).
}

    \label{fig:throughput}
\end{figure}

\paragraph{Distillation.}
\label{subsec:exp_distillation}
We distill VimoTracker into VimoTracker-Fast, a 195M-parameter
TAPNext++ student with over $10\times$ fewer parameters.
The student improves on the original TAPNext++ by
5.6 PCK points on the challenging group and 4.7 points
on TAP-Vid, where it reaches 81.8 mean PCK
(\cref{tab:distillation_main}).
It outperforms every prior tracker in mean PCK, AJ, and OA
in both groups (\cref{tab:tracker_comparison_full}).
Running at approximately 120 frames per second on an
H200 GPU, it substantially advances the
accuracy--throughput Pareto front
(\cref{fig:throughput}).

\subsection{Analysis and Ablations}
\label{subsec:exp_analysis}

\paragraph{Video model adaptation.}
\label{subsec:exp_video_model}

We compare direct prediction with feature extraction using the same full
Wan-1.3B backbone, temporal compression, 61-frame context, training data,
and training schedule (\cref{tab:backbone_role}).
Both variants retain the original query appearance through persistent
anchors and are trained on rollouts over consecutive windows.
Each variant uses a separate local refiner trained using its own coarse
predictions, following the same refinement recipe.

Direct prediction improves mean PCK by 2.3 points on Challenging
and 1.4 points on TAP-Vid within the initial 61-frame window,
before any handover.
Over full sequences, these advantages grow to 4.7 and 5.2
points, respectively.
With feature extraction, the backbone computes query-independent video
features, while the tracking head processes the query appearance and
predictions carried forward from preceding windows.
Direct prediction instead lets the pretrained backbone itself reason
about these correspondences.
The widening advantage supports learning to preserve query identity
and handle imperfect handovers within the backbone.

We additionally report a DiTracker-style reference, which removes
temporal VAE compression and incorporates a purpose-built high-resolution
ResNet branch (\cref{subsec:ditracker_baseline}).
Since this branch already supplies high-resolution matching features,
we report the reference without an additional external refiner.
Results for all methods with and without our refiner are provided
in~\cref{sec:backbone_role_full}. We further investigate backbone pretraining
in~\cref{sec:pretraining}.

\begin{table}[t]
    \centering
    \caption{
        \textbf{Direct prediction improves tracking within and across windows.}
        Letting the pretrained video backbone itself reason about point
        correspondences outperforms using it as a feature extractor for a separate
        tracking head.
        With the same Wan-1.3B backbone, training recipe, and separately trained
        local refiners, direct prediction achieves higher mean PCK within the
        initial 61 frames ($\le$61), and its advantage grows over full sequences
        (Full).
        $^\dagger$Our DiTracker-style reference
        (\cref{subsec:ditracker_baseline}).
    }
    \label{tab:backbone_role}
    \small
    \setlength{\tabcolsep}{6pt}
    \begin{tabular}{@{}l cc cc@{}}
        \toprule
        & \multicolumn{2}{c}{Challenging}
            & \multicolumn{2}{c}{TAP-Vid} \\
        \cmidrule(lr){2-3}\cmidrule(lr){4-5}
        Backbone Role
            & $\le$61 & Full
            & $\le$61 & Full \\
        \midrule
        Feature Extraction
            & 68.5 & 59.0 & 85.4 & 76.3 \\
        \rowcolor{gray!12}
        Direct Prediction
            & \textbf{70.8} & \textbf{63.7} & \textbf{86.8} & \textbf{81.5} \\
        \midrule
        \textcolor{gray}{DiTracker$^\dagger$}
            & \textcolor{gray}{68.2} & \textcolor{gray}{58.2}
            & \textcolor{gray}{86.3} & \textcolor{gray}{78.5} \\
        \bottomrule
    \end{tabular}
\end{table}

\begin{figure}[t]
    \centering
    \begin{minipage}[c]{0.54\columnwidth}
        \centering
        \includegraphics[width=\linewidth]{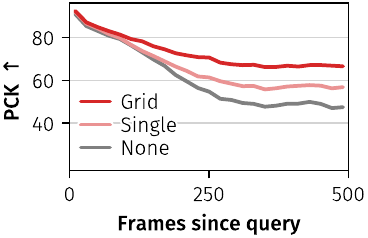}
    \end{minipage}\hfill
    \begin{minipage}[c]{0.44\columnwidth}
        \centering
        \footnotesize
        \setlength{\tabcolsep}{3pt}
        \renewcommand{\arraystretch}{0.891}%
        \raisebox{9.15pt}[0pt][0pt]{\begin{tabular}{l cc}
            \toprule
            & \multicolumn{2}{c}{$\delta^x_{\mathrm{avg}}$} \\
            \cmidrule(lr){2-3}
            Anchor & Chall. & TAP-V. \\
            \midrule
            None & 60.5 & 77.9 \\
            Single token & 61.5 & 79.7 \\
            \rowcolor{gray!12} Grid (Ours) & \textbf{63.7} & \textbf{81.5} \\
            \bottomrule
        \end{tabular}}
    \end{minipage}\par
    \caption{
        \textbf{Preserving query identity across windows.}
        Left: Mean PCK over frames since the query on
        every point tracked for $\geq 500$ frames after its query.
        Right: Mean PCK on the two groups of
        \cref{tab:tracker_comparison}.
        All variants use Wan-1.3B with local refinement and a
        21-frame overlap.
    }
    \label{fig:query_anchor}
\end{figure}

\paragraph{Appearance anchors.}
An appearance anchor retains a visual reference of the query once the
query frame leaves the current inference window.
We compare tracking without an anchor, with a single-token
anchor, and with the grid anchor used in our final model
(\cref{fig:query_anchor}).
We train all three variants separately using the same training schedule.
All variants retain the 21-frame overlap between windows.
The grid anchor improves mean PCK over no anchor by
3.1 points on the challenging group and 3.6 points on
TAP-Vid, and over a single token by 2.2 and 1.8 points,
respectively.
The variants perform similarly shortly after the query,
but their accuracy diverges over longer horizons:
the grid anchor substantially slows the decline in PCK, while PCK drops fastest without an anchor (\cref{fig:query_anchor}).
In \cref{sec:redetection}, we additionally analyze re-detection after occlusions of different lengths.
We further ablate history corruption and dropout during training
in~\cref{sec:history_ablation}.

\paragraph{Local refinement.}
\label{subsec:exp_refiner}

Local refinement transfers the video models' strong coarse localization
into fine spatial precision, improving both backbones in both benchmark
groups (\cref{tab:tracker_comparison_full}).
For Cosmos, it raises PCK at one pixel by 3.4 points on Challenging
and 2.8 points on TAP-Vid, while PCK at 16 pixels remains essentially
unchanged (\cref{fig:pck_curves}).
The component ablations show that training on the video model's
own predictions contributes most to refinement accuracy.
Cost volumes also improve performance, while a second refinement
update provides a smaller additional gain
(\cref{tab:refiner_ablation}).
We additionally compare the effect of applying a shared refiner
to all trackers in~\cref{tab:shared_refiner}.

\begin{table}[t]
    \centering
    \caption{
        \textbf{Refiner design.} Each row removes or changes one component of our refiner; all refiners share the
        training recipe and refine the same coarse tracks of VimoTracker-Cosmos.
        PCK at 1 and 2\,px ($\delta^{1}$, $\delta^{2}$, \%) and $\delta^x_{\mathrm{avg}}$, averaged over the
        Challenging and TAP-Vid groups of \cref{tab:tracker_comparison}.
    }
    \label{tab:refiner_ablation}
    \small
    \setlength{\tabcolsep}{3pt}
    \begin{tabular}{l ccc ccc}
        \toprule
        & \multicolumn{3}{c}{Challenging} & \multicolumn{3}{c}{TAP-Vid} \\
        \cmidrule(lr){2-4}\cmidrule(lr){5-7}
        & $\delta^{1}$ & $\delta^{2}$ & $\delta^x_{\mathrm{avg}}$ & $\delta^{1}$ & $\delta^{2}$ & $\delta^x_{\mathrm{avg}}$ \\
        \midrule
        \textcolor{gray}{No refiner} & \textcolor{gray}{23.2} & \textcolor{gray}{45.5} & \textcolor{gray}{63.3} & \textcolor{gray}{53.7} & \textcolor{gray}{73.4} & \textcolor{gray}{81.7} \\
        \rowcolor{gray!12} Ours & 26.6 & 49.1 & 65.1 & 56.5 & 75.7 & 82.9 \\
        \midrule
        w/o cost volumes & 25.8 & 48.4 & 64.7 & 56.0 & 75.2 & 82.6 \\
        single step ($K = 1$) & 26.5 & 48.9 & 65.0 & 56.5 & 75.6 & 82.8 \\
        w/o own errors & 25.3 & 47.7 & 64.4 & 55.1 & 74.4 & 82.2 \\
        \bottomrule
    \end{tabular}
\end{table}

\paragraph{Distillation.}
We vary the pseudo-label teacher while keeping the TAPNext++
student and fine-tuning recipe fixed
(\cref{tab:distillation_main}; teacher PCK is in~\cref{tab:distillation_avg}).
Our Cosmos teacher improves challenging-group PCK by
3.8 points over self-training, 3.7 points over CoWTracker, and 2.8 points over
Track-On-R supervision, showing that the supervision
source matters beyond additional fine-tuning on real videos.
On TAP-Vid, Track-On-R supervision comes close (81.7 vs.\ 81.8),
so the teacher's advantage shows mainly on the challenging group.
Our Wan teacher also yields a stronger student than all three baselines on the challenging group (58.8, 2.0 points above Track-On-R).

\begin{table}[!htbp]
    \centering
    \caption{
        \textbf{Distillation into TAPNext++.}
        Mean PCK (\%) over both benchmark groups.
        Fine-tuned variants share the student initialization,
        training videos, augmentations, and fine-tuning recipe,
        only the pseudo-label teacher changes.
    }
    \label{tab:distillation_main}
    \small
    \begin{tabular}{lcc}
        \toprule
        Pseudo-label teacher & Challenging & TAP-Vid \\
        \midrule
        -- (Original TAPNext++) & 54.0 & 77.1 \\
        Self-training & 55.8 & 79.5 \\
        CoWTracker & 55.9 & 81.2 \\
        Track-On-R & 56.8 & 81.7 \\
        \midrule
        VimoTracker-Wan & 58.8 & 81.7 \\
        VimoTracker-Cosmos & \textbf{59.6} & \textbf{81.8} \\
        \multicolumn{1}{l}{\footnotesize\color[RGB]{30,120,60}\quad vs.\ student baseline}
        & \footnotesize{\color[RGB]{30,120,60}$\scriptscriptstyle\blacktriangle$+5.6}
        & \footnotesize{\color[RGB]{30,120,60}$\scriptscriptstyle\blacktriangle$+4.7} \\
        \bottomrule
    \end{tabular}
\end{table}

\section{Conclusion}
\label{sec:conclusion}
We demonstrate that video models expose their pretrained motion
understanding better when they reason directly about point correspondences rather than
serve as feature extractors.
We translate their robust coarse localization into fine spatial precision
through a decomposition into global trajectory prediction and lightweight
local refinement.
Across two video backbones, our trackers establish a new state of the art
on ten benchmarks, with particularly large gains on challenging real-world
videos.
We distill these capabilities into a student with over $10\times$ fewer
parameters and approximately $6\times$ higher throughput that still
outperforms all prior trackers in mean PCK in both benchmark groups,
advancing the accuracy--throughput Pareto front.

\section*{Acknowledgments}

This project has been supported by the Horizon Europe project ELLIOT (GA No.\ 101214398), the project ``GeniusRobot’' (01IS24083) funded by the Federal Ministry of Research, Technology and Space (BMFTR), the BMWE ZIM-project (No.\ KK5785001LO4) ``conIDitional LoRA’‘, and the German Federal Ministry for Economic Affairs and Energy within the project ``NXT GEN AI METHODS - Generative Methoden für Perzeption, Prädiktion und Planung’’. The authors gratefully acknowledge the Gauss Center for Supercomputing for providing compute through the NIC on JUWELS/JUPITER at JSC and the HPC resources supplied by the NHR@FAU Erlangen.

We thank Nick Stracke, Johannes Schusterbauer, Ming Gui, Tommaso Martorella and Felix Krause for insightful discussions that helped shape this project.
Further, we would like to thank Owen Vincent for continuous technical support.

\section*{LLM Usage Statement}
\label{sec}
We used LLM assistants (ChatGPT, OpenAI; Claude, Anthropic) to discuss research ideas, methodological choices, and experimental designs. Coding agents (Codex, OpenAI; Claude, Anthropic) also implemented parts of the code and ran experiments and evaluations under our direction. LLMs assisted with drafting, restructuring, and editing manuscript
passages and provided reviewer-style feedback on manuscript drafts. LLMs helped identify additional related work; all suggested references included in the paper were manually checked against their original sources. The authors made the final research decisions and take full responsibility for the methodology, reported results, and manuscript.

    \small
    \bibliographystyle{ieeenat_fullname}
    \bibliography{main}

\clearpage
\setcounter{page}{1}
\maketitlesupplementary

\section{Evaluation Details and Extended Results}
\label{sec:full_results}

\subsection{Evaluation Protocol}
\label{subsec:eval_protocol}

\paragraph{Benchmark protocols.}
All trackers are evaluated in a common harness on the same frames, queries, and clip lengths, following each
benchmark's established protocol.
The four TAP-Vid datasets (DAVIS, Kinetics, RGB-Stacking, and RoboTAP) follow the official TAP-Vid protocol:
frames at $256 \times 256$, with every point queried at its first visible frame.
CroHD and Horse10 follow the protocol of AllTracker, and ITTO-MOSE is scored with its official track-macro metrics.
Penn Action and TigDog have no established point-tracking protocol; there, we query every point at its first visible
frame, as in TAP-Vid.
TigDog~\cite{del2014recovering, del2015articulated} uses all 96 tiger and 79 horse shots, each truncated before its
first scene cut or switch of the labelled animal.
Following AllTracker, frames larger than $384 \times 512$ pixels (only those of ITTO-MOSE) are resized to
$384 \times 512$; each tracker then resizes them to its own input resolution.

\paragraph{Query handling.}
Every tracker receives all benchmark queries of a clip at once.
Our model processes them in chunks of up to 32 queries, without auxiliary support points.
CoTracker3's offline predictor adds a $6 \times 6$ support grid, while its windowed predictor uses none.
AllTracker and CoWTracker predict dense tracks for each distinct query
frame, from which we sample the requested points.

\paragraph{Metrics.}
PCK and AJ average thresholds $\{1,2,4,8,16\}$ at canonical
$256 \times 256$ resolution.
ITTO-MOSE uses official track-macro aggregation for all three metrics;
all other datasets use video-macro aggregation.
Horse10 lacks explicit occlusion annotations, so we report PCK only
and exclude it from group averages of OA and AJ.

\paragraph{Comparison with self-reported results.}
Our AllTracker and CoWTracker results on Kinetics and RoboTAP are lower than reported because both papers evaluate
these datasets with AllTracker's protocol instead of TAP-Vid's. It starts each clip at the frame with the most points
visible there and later (at most 600 frames), queries only the points visible in that frame, uses two of RoboTAP's
five splits, and resizes the native frames directly to $384 \times 512$.
Implemented in our harness, this protocol reproduces the reported results: AllTracker reaches 72.4 and 82.8
$\delta^x_{\mathrm{avg}}$ on Kinetics and RoboTAP (reported: 72.3 and 83.4), CoWTracker 73.1 and 83.6 (reported:
73.1 and 83.4), and CoTracker3 71.8 and 80.8 (reported by AllTracker: 71.8 and 81.6).
On DAVIS and RGB-Stacking, where the two protocols coincide, we match or exceed the reported results.
We keep the TAP-Vid protocol, which scores every annotated point and does not use ground-truth visibility to select
clips or points. CoTracker3 also reproduces its authors' results under this protocol (68.5 and 78.9; reported: 68.5 and
78.8).
Under AllTracker's protocol, VimoTracker still leads with 75.1 and 84.7, compared with 73.6 and 84.2 for
Track-On-R and 73.1 and 83.6 for CoWTracker.

\subsection{Extended Results}
\label{subsec:full_results_table}

\Cref{tab:tracker_comparison_full} complements \cref{tab:tracker_comparison} with occlusion accuracy (OA) and
average Jaccard (AJ) on every dataset and as group averages, and adds further baselines~\cite{tesfaldet2025generative}
and our distilled student.

\begin{table*}[t]
    \centering
    \caption{
        \textbf{Full tracking results.} Average PCK ($\delta^x_{\mathrm{avg}}$),
        occlusion accuracy (OA), and average Jaccard (AJ), all in \%,
        on the TAP-Vid datasets (top) and the challenging datasets (bottom)
        of~\cref{tab:tracker_comparison}.
        Avg: mean over the datasets of each group, as in \cref{tab:tracker_comparison}; Horse10 has no occlusion
        labels and enters only the $\delta^x_{\mathrm{avg}}$ average.
        The refiner keeps the backbone's visibility predictions, so OA is unchanged by refinement.
        $^\ddagger$Windowed CoWTracker on CroHD, RoboTAP, and TigDog.
    }
    \label{tab:tracker_comparison_full}
    \small
    \setlength{\tabcolsep}{3pt}
    \begin{adjustbox}{max width=\linewidth}
    \begin{tabular}{lr ccc ccc ccc ccc >{\columncolor{gray!12}}c>{\columncolor{gray!12}}c>{\columncolor{gray!12}}c}
    \toprule
    Tracker & \#params & \multicolumn{3}{c}{DAVIS} & \multicolumn{3}{c}{Kinetics} & \multicolumn{3}{c}{RGB-Stacking} & \multicolumn{3}{c}{RoboTAP} & \multicolumn{3}{>{\columncolor{gray!12}}c}{TAP-Vid Avg} \\
    \cmidrule(lr){3-5}\cmidrule(lr){6-8}\cmidrule(lr){9-11}\cmidrule(lr){12-14}\cmidrule(lr){15-17}
    & (M) & $\delta^x_{\mathrm{avg}}$ & OA & AJ & $\delta^x_{\mathrm{avg}}$ & OA & AJ & $\delta^x_{\mathrm{avg}}$ & OA & AJ & $\delta^x_{\mathrm{avg}}$ & OA & AJ & $\delta^x_{\mathrm{avg}}$ & OA & AJ \\
    \midrule
    GenPT & 13 & 77.1 & 88.3 & 62.8 & 64.8 & 81.0 & 46.9 & 79.0 & 79.2 & 53.7 & 76.9 & 81.7 & 56.5 & 74.5 & 82.6 & 55.0 \\
    BootsTAPNext & 195 & 79.5 & 92.2 & 66.5 & 66.8 & 86.8 & 53.6 & 78.5 & 86.9 & 65.7 & 75.1 & 88.7 & 64.0 & 75.0 & 88.6 & 62.5 \\
    TAPNext++ & 195 & 79.9 & 92.1 & 66.6 & 68.4 & 88.7 & 54.0 & 84.8 & 95.2 & 73.4 & 75.1 & 89.9 & 61.2 & 77.1 & 91.5 & 63.8 \\
    CoTracker3 (windowed) & 26 & 78.0 & 90.8 & 65.3 & 68.5 & 88.4 & 55.4 & 82.9 & 91.1 & 69.9 & 78.9 & 91.1 & 66.2 & 77.1 & 90.4 & 64.2 \\
    CoTracker3 (offline) & 26 & 77.2 & 88.2 & 62.6 & 68.0 & 84.9 & 54.2 & 84.9 & 88.6 & 74.3 & 77.8 & 88.2 & 64.4 & 77.0 & 87.5 & 63.9 \\
    Track-On2 & 53 & 79.8 & 92.0 & 66.9 & 68.8 & 89.2 & 54.5 & 80.2 & 78.9 & 60.5 & 79.7 & 92.8 & 66.8 & 77.1 & 88.2 & 62.2 \\
    Track-On-R & 53 & 80.1 & 92.4 & \underline{67.7} & 71.0 & 90.5 & 57.8 & 82.6 & 87.9 & 67.6 & \underline{82.6} & \underline{94.0} & \underline{70.9} & 79.1 & 91.2 & 66.0 \\
    AllTracker & 17 & 76.9 & 88.7 & 63.7 & 69.4 & 89.1 & 56.8 & 90.1 & 92.9 & 81.4 & 80.9 & 92.1 & 68.7 & 79.3 & 90.7 & 67.6 \\
    CoWTracker & 975 & 78.6 & 89.6 & 63.1 & 70.1 & 90.3 & 56.1 & 93.3 & 94.3 & 84.4 & 81.2$^\ddagger$ & 92.1$^\ddagger$ & 67.7$^\ddagger$ & 80.8 & 91.6 & 67.8 \\
    DiTracker & 1,969 & 77.7 & 85.1 & 62.7 & 67.6 & 84.8 & 54.7 & 86.4 & 89.1 & 77.1 & 78.2 & 89.0 & 66.5 & 77.5 & 87.0 & 65.2 \\
    \midrule
    VimoTracker-Wan w/o Refiner & 1,633 & 77.6 & 92.1 & 64.1 & 69.8 & \underline{91.2} & 56.5 & 92.8 & 95.7 & 84.3 & 79.1 & 93.6 & 66.7 & 79.8 & 93.2 & 67.9 \\
    \rowcolor{gray!12} VimoTracker-Wan & 1,664 & \underline{80.5} & 92.1 & 66.8 & \underline{71.4} & \underline{91.2} & 57.9 & 93.0 & 95.7 & 84.5 & 81.0 & 93.6 & 68.6 & 81.5 & 93.2 & 69.4 \\
    \addlinespace
    VimoTracker-Cosmos w/o Refiner & 2,340 & 78.9 & \textbf{93.4} & 66.3 & 71.3 & \textbf{91.3} & 57.7 & \underline{94.9} & \underline{96.3} & \underline{87.7} & 81.5 & \textbf{94.5} & 69.8 & 81.7 & \textbf{93.9} & \underline{70.4} \\
    \rowcolor{gray!12} VimoTracker-Cosmos & 2,371 & \textbf{81.1} & \textbf{93.4} & \textbf{68.4} & \textbf{72.4} & \textbf{91.3} & \textbf{58.6} & \textbf{95.1} & \underline{96.3} & \textbf{88.1} & \textbf{82.8} & \textbf{94.5} & \textbf{71.1} & \textbf{82.9} & \textbf{93.9} & \textbf{71.6} \\
    \midrule
    VimoTracker-Fast & 195 & 80.4 & \underline{92.7} & 67.3 & \underline{71.4} & 91.1 & \underline{58.0} & 92.8 & \textbf{96.4} & 85.4 & \underline{82.6} & \underline{94.0} & 70.7 & \underline{81.8} & \underline{93.5} & 70.3 \\
    \bottomrule
    \end{tabular}
    \end{adjustbox}

    \vspace{3mm}

    \begin{adjustbox}{max width=\linewidth}
    \begin{tabular}{lr ccc ccc c ccc ccc ccc >{\columncolor{gray!12}}c>{\columncolor{gray!12}}c>{\columncolor{gray!12}}c}
    \toprule
    Tracker & \#params & \multicolumn{3}{c}{CroHD} & \multicolumn{3}{c}{DAVIS-C} & Horse10 & \multicolumn{3}{c}{ITTO-MOSE} & \multicolumn{3}{c}{Penn Action} & \multicolumn{3}{c}{TigDog} & \multicolumn{3}{>{\columncolor{gray!12}}c}{Chall.\ Avg} \\
    \cmidrule(lr){3-5}\cmidrule(lr){6-8}\cmidrule(lr){9-9}\cmidrule(lr){10-12}\cmidrule(lr){13-15}\cmidrule(lr){16-18}\cmidrule(lr){19-21}
    & (M) & $\delta^x_{\mathrm{avg}}$ & OA & AJ & $\delta^x_{\mathrm{avg}}$ & OA & AJ & $\delta^x_{\mathrm{avg}}$ & $\delta^x_{\mathrm{avg}}$ & OA & AJ & $\delta^x_{\mathrm{avg}}$ & OA & AJ & $\delta^x_{\mathrm{avg}}$ & OA & AJ & $\delta^x_{\mathrm{avg}}$ & OA & AJ \\
    \midrule
    GenPT & 13 & 55.4 & 70.4 & 31.3 & 68.8 & 83.7 & 52.2 & 46.9 & 51.5 & 72.5 & 35.1 & 55.2 & 84.7 & 42.5 & 45.7 & 74.5 & 29.9 & 53.9 & 77.1 & 38.2 \\
    BootsTAPNext & 195 & 36.1 & 72.5 & 26.1 & 70.2 & 88.3 & 55.9 & 49.6 & 49.2 & 79.0 & 38.3 & 57.1 & 87.6 & 44.7 & 48.1 & 76.4 & 34.0 & 51.7 & 80.8 & 39.8 \\
    TAPNext++ & 195 & 44.1 & 76.9 & 26.8 & 66.6 & 88.2 & 53.0 & 52.6 & 52.6 & 79.2 & 39.3 & 58.2 & 89.9 & 46.2 & 50.0 & 82.7 & 34.5 & 54.0 & 83.4 & 40.0 \\
    CoTracker3 (windowed) & 26 & 45.5 & 71.5 & 30.5 & 70.7 & 87.2 & 57.4 & 49.8 & 52.6 & 79.0 & 40.5 & 55.7 & 85.7 & 44.1 & 46.3 & 72.5 & 32.3 & 53.4 & 79.2 & 41.0 \\
    CoTracker3 (offline) & 26 & 41.2 & 68.8 & 25.5 & 69.4 & 81.9 & 52.6 & 45.7 & 51.3 & 77.7 & 36.8 & 55.4 & 69.1 & 38.3 & 44.9 & 62.5 & 27.6 & 51.3 & 72.0 & 36.1 \\
    Track-On2 & 53 & 48.6 & 75.8 & 29.3 & 69.3 & 86.8 & 54.4 & 48.6 & 54.0 & 79.4 & 40.9 & 55.0 & 85.8 & 42.3 & 47.5 & 78.8 & 32.5 & 53.8 & 81.3 & 39.9 \\
    Track-On-R & 53 & 55.4 & \underline{79.1} & 37.1 & 72.5 & 88.9 & 58.6 & 53.2 & 56.6 & 81.5 & \underline{43.8} & 56.8 & 85.6 & 44.5 & 50.4 & 78.2 & 35.1 & 57.5 & 82.6 & 43.8 \\
    AllTracker & 17 & 44.2 & 71.3 & 29.9 & 67.3 & 82.4 & 52.9 & 50.1 & 56.0 & 80.6 & 43.0 & 56.6 & 85.2 & 44.9 & 48.8 & 72.0 & 34.4 & 53.8 & 78.3 & 41.0 \\
    CoWTracker & 975 & 42.9$^\ddagger$ & 68.0$^\ddagger$ & 25.1$^\ddagger$ & 71.9 & 88.3 & 56.2 & 51.6 & 55.1 & 79.1 & 40.8 & 57.3 & 91.0 & 45.6 & 51.1$^\ddagger$ & 82.3$^\ddagger$ & 35.8$^\ddagger$ & 55.0 & 81.7 & 40.7 \\
    DiTracker & 1,969 & 43.5 & 62.0 & 25.2 & 71.0 & 78.2 & 53.7 & 45.2 & 54.5 & 79.3 & 41.0 & 57.5 & 75.6 & 42.1 & 45.2 & 60.6 & 28.9 & 52.8 & 71.1 & 38.2 \\
    \midrule
    VimoTracker-Wan w/o Refiner & 1,633 & 63.8 & 75.8 & 38.7 & 70.9 & 89.7 & 56.2 & 64.1 & 53.7 & 82.0 & 40.4 & 59.2 & \textbf{92.3} & 47.8 & 56.1 & \underline{86.5} & 41.5 & 61.3 & \underline{85.3} & 44.9 \\
    \rowcolor{gray!12} VimoTracker-Wan & 1,664 & 66.3 & 75.8 & \underline{40.4} & \underline{73.9} & 89.7 & 58.7 & \underline{67.5} & \underline{57.2} & 82.0 & 43.2 & \underline{59.7} & \textbf{92.3} & \underline{48.2} & 57.4 & \underline{86.5} & 42.4 & \underline{63.7} & \underline{85.3} & \underline{46.6} \\
    \addlinespace
    VimoTracker-Cosmos w/o Refiner & 2,340 & \underline{66.5} & 72.6 & 39.7 & 72.5 & \underline{90.3} & 57.9 & 67.3 & 56.4 & \textbf{83.8} & 42.7 & 59.5 & \underline{92.2} & 48.0 & \underline{57.5} & \textbf{87.0} & \underline{43.0} & 63.3 & 85.2 & 46.3 \\
    \rowcolor{gray!12} VimoTracker-Cosmos & 2,371 & \textbf{68.3} & 72.6 & \textbf{40.8} & \textbf{74.6} & \underline{90.3} & \textbf{59.8} & \textbf{70.2} & \textbf{58.8} & \textbf{83.8} & \textbf{44.8} & \textbf{59.9} & \underline{92.2} & \textbf{48.3} & \textbf{58.5} & \textbf{87.0} & \textbf{43.7} & \textbf{65.1} & 85.2 & \textbf{47.5} \\
    \midrule
    VimoTracker-Fast & 195 & 55.6 & \textbf{82.3} & 36.5 & 73.0 & \textbf{90.5} & \underline{58.9} & 59.4 & 56.1 & \underline{82.1} & 43.3 & 59.5 & 91.8 & 47.6 & 54.1 & 84.4 & 38.3 & 59.6 & \textbf{86.2} & 44.9 \\
    \bottomrule
    \end{tabular}
    \end{adjustbox}
\end{table*}

\subsection{Additional Datasets}
\label{subsec:additional_datasets}

\Cref{tab:additional_datasets} extends the evaluation with five additional challenging datasets, covering egocentric
videos, animal motion, crowded bee colonies, surgical tissue deformed by instruments, and figure skating.
EgoPoints has 517 egocentric sequences of up to 2,362 frames.
The bee colony has 15 clips with 3,410 annotated bees.
STIR comprises the 32 test clips of the 2025 challenge (13 to 2,073 frames), with 234 points marked by tattoos
visible only in infrared.
Skating uses the figure-skating jumps of AthletePose3D (756 test views of 63 jumps, filmed by 12 static cameras at
60\,fps), with the 48 skin-surface markers of its markerless motion capture projected into each view as ground truth.
On DAVIS-Animals, Bees, and Skating, each point is queried at its first labelled frame, and every later labelled frame
is scored at $256\times256$ (video-macro).
STIR labels only the first and last frames, without correspondences, so, following its protocol, each point's
last-frame prediction is scored against the nearest labelled end position (pooled over points).

\begin{table}[t]
    \centering
    \caption{
        \textbf{Additional challenging datasets.} $\delta^x_{\mathrm{avg}}$ (\%) on EgoPoints~\cite{darkhalil2025egopoints} (long egocentric
        videos), Animals (animal keypoints of DAVIS-Animals~\cite{pan2025animal}), Bees (a crowded honeybee
        colony~\cite{bozek2021markerless}), STIR~\cite{schmidt2024surgical} (surgical footage of tissue deformed by instruments), and Skating~\cite{yeung2025athletepose3d}
        (figure-skating jumps of AthletePose3D).
        $^\ddagger$Official 100-frame windows; the full model runs out of memory on EgoPoints and Bees.
        $^\P$Chunks of at most 800 frames, each starting with the query frame; the full model runs out of memory.
    }
    \label{tab:additional_datasets}
    \footnotesize
    \setlength{\tabcolsep}{2.5pt}
    \begin{tabular}{@{}lccccc@{}}
    \toprule
    Tracker & EgoPoints & Animals & Bees & STIR & Skating \\
    \midrule
    GenPT & 46.5 & 46.6 & 54.1 & 80.0 & 50.7 \\
    BootsTAPNext & 33.6 & 45.8 & 40.1 & 79.5 & 52.3 \\
    TAPNext++ & 58.1 & 48.8 & 45.2 & 79.9 & 57.9 \\
    CoTracker3 (wind.) & 54.4 & 48.5 & 52.9 & 81.4 & 47.8 \\
    CoTracker3 (offl.) & 57.4 & 48.1 & 47.6 & 81.7 & 48.1 \\
    Track-On2 & 57.5 & 47.3 & 52.7 & 83.2 & 44.7 \\
    Track-On-R & \underline{67.3} & 48.4 & 54.5 & \underline{84.5} & 52.1 \\
    AllTracker & 62.0 & 49.7 & 48.1 & 81.8 & 53.4 \\
    CoWTracker & 64.9$^\ddagger$ & 49.9 & 46.0$^\ddagger$ & 83.9$^\ddagger$ & 55.6$^\ddagger$ \\
    DiTracker & 56.2$^\P$ & 49.2 & 55.8 & 82.5$^\P$ & 44.6 \\
    \midrule
    VimoTracker-Wan & 62.6 & \underline{54.6} & \textbf{69.2} & \underline{84.5} & 56.9 \\
    \quad w/o Refiner & 59.4 & 52.9 & 66.9 & 84.0 & 55.2 \\
    \addlinespace
    VimoTracker-Cosmos & \textbf{67.4} & \textbf{55.3} & \underline{67.6} & \textbf{85.0} & \textbf{59.6} \\
    \quad w/o Refiner & 64.6 & 54.2 & 65.7 & \underline{84.5} & \underline{58.6} \\
    \bottomrule
    \end{tabular}
\end{table}

\subsection{Analysis of Local Refinement}
\label{subsec:refinement_analysis}

\begin{figure}[!htbp]
    \centering
    \includegraphics[width=\linewidth]{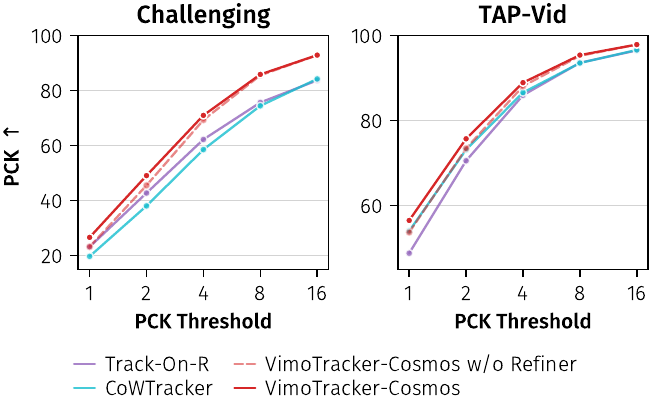}
    \caption{
        \textbf{Local refinement improves precision while preserving robust localization.} PCK at individual thresholds for VimoTracker-Cosmos with and without its refiner, Track-On-R, and CoWTracker, averaged across datasets within each benchmark group. Refinement primarily improves fine localization while preserving coarse localization.
    }
    \label{fig:pck_curves}
\end{figure}

\paragraph{PCK across thresholds.}
\Cref{fig:pck_curves} breaks the average PCK of \cref{tab:tracker_comparison} down into its thresholds,
averaged with equal weight over the six Challenging and the four TAP-Vid datasets, for our Cosmos model with and without
local refinement, alongside the strongest Challenging and TAP-Vid baselines, Track-On-R and CoWTracker.
\Cref{tab:pck_thresholds} reports the same per-threshold averages for every tracker of \cref{tab:tracker_comparison}.

\begin{table*}[!t]
    \centering
    \caption{
        \textbf{PCK across thresholds for all trackers.} PCK at each threshold (pixels at $256\times256$), averaged with equal weight over the six Challenging and the four TAP-Vid datasets. Avg, the mean over thresholds, equals the Avg columns of \cref{tab:tracker_comparison}.
    }
    \label{tab:pck_thresholds}
    \setlength{\tabcolsep}{4pt}
    \begin{tabular}{l ccccc>{\columncolor{gray!12}}c c ccccc>{\columncolor{gray!12}}c}
    \toprule
    & \multicolumn{6}{c}{Challenging} && \multicolumn{6}{c}{TAP-Vid} \\
    \cmidrule(lr){2-7}\cmidrule(lr){9-14}
    PCK threshold (px) & 1 & 2 & 4 & 8 & 16 & Avg && 1 & 2 & 4 & 8 & 16 & Avg \\
    \midrule
    BootsTAPNext & 19.2 & 36.0 & 54.8 & 69.9 & 78.6 & 51.7 &  & 45.6 & 66.2 & 81.2 & 89.0 & 92.8 & 75.0 \\
    TAPNext++ & 18.7 & 36.3 & 57.5 & 74.1 & 83.6 & 54.0 &  & 49.4 & 68.6 & 83.1 & 90.5 & 93.8 & 77.1 \\
    CoTracker3 (wind.) & 20.4 & 38.1 & 57.2 & 71.3 & 80.3 & 53.4 &  & 47.9 & 68.7 & 83.2 & 90.8 & 94.6 & 77.1 \\
    Track-On2 & 21.0 & 38.9 & 57.2 & 71.3 & 80.8 & 53.8 &  & 46.8 & 68.3 & 83.5 & 91.6 & 95.5 & 77.1 \\
    Track-On-R & 23.2 & 42.7 & 62.2 & 75.6 & 83.7 & 57.5 &  & 48.8 & 70.5 & 85.9 & 93.6 & 96.5 & 79.1 \\
    AllTracker & 19.1 & 37.2 & 57.6 & 72.9 & 82.3 & 53.8 &  & 51.4 & 70.9 & 85.5 & 92.8 & 96.1 & 79.3 \\
    CoWTracker & 19.7 & 38.1 & 58.5 & 74.4 & 84.2 & 55.0 &  & 54.0 & 73.1 & 86.6 & 93.5 & 96.6 & 80.8 \\
    DiTracker & 20.7 & 37.8 & 56.1 & 70.2 & 79.4 & 52.8 &  & 49.3 & 69.8 & 83.6 & 90.6 & 94.1 & 77.5 \\
    \midrule
    VimoTracker-Wan w/o Refiner & 21.7 & 43.1 & 66.6 & 83.4 & \underline{91.6} & 61.3 &  & 51.8 & 71.0 & 85.9 & 93.6 & 96.9 & 79.8 \\
    VimoTracker-Wan & \underline{26.1} & \underline{47.7} & 69.0 & 83.9 & \underline{91.6} & \underline{63.7} &  & \underline{55.3} & \underline{74.0} & 87.3 & 93.9 & 96.9 & 81.5 \\
    \addlinespace
    VimoTracker-Cosmos w/o Refiner & 23.2 & 45.5 & \underline{69.3} & \underline{85.5} & \textbf{92.8} & 63.3 &  & 53.7 & 73.4 & \underline{88.1} & \underline{95.2} & \underline{97.8} & \underline{81.7} \\
    VimoTracker-Cosmos & \textbf{26.6} & \textbf{49.1} & \textbf{71.0} & \textbf{85.8} & \textbf{92.8} & \textbf{65.1} &  & \textbf{56.5} & \textbf{75.7} & \textbf{88.9} & \textbf{95.4} & \textbf{97.9} & \textbf{82.9} \\
    \bottomrule
    \end{tabular}
\end{table*}

\paragraph{Baseline refinement analysis.}
To compare how much each tracker benefits from the same local refinement stage, \cref{tab:shared_refiner} applies one fixed refiner to the predictions of every tracker.
To keep this comparison fair, the refiner is trained only on synthetically perturbed ground-truth tracks, without predictions from any tracker (``w/o own errors'' in \cref{tab:refiner_ablation}).
Its gains are therefore much smaller than those of our dedicated refiners, which are trained on the predictions of the model they refine: at one pixel on the Challenging group, it adds 2.0 points for VimoTracker-Cosmos w/o Refiner and 2.3 for VimoTracker-Wan w/o Refiner, compared with 3.4 and 4.4 with their dedicated refiners (\cref{tab:pck_thresholds}).
Even so, it helps our models more than prior trackers: on the Challenging group, it raises PCK at one pixel by at most 1.2 points for prior trackers and by only 0.3 points for Track-On-R.
On TAP-Vid, the gains are 1.4 and 2.0 points for VimoTracker-Cosmos w/o Refiner and VimoTracker-Wan w/o Refiner and 0.2 to 1.4 points for prior trackers, again with only 0.3 points for Track-On-R.

\begin{table*}[t]
    \centering
    \caption{
        \textbf{A shared refiner applied to all trackers.} PCK at one pixel and average PCK ($\delta^x_{\mathrm{avg}}$), averaged over the six Challenging and the four TAP-Vid datasets, for each tracker's predictions without and with the same fixed refiner. The refiner is trained only on synthetically perturbed ground-truth tracks, without prediction errors of any tracker, so that it favors none of them. Its gains are therefore smaller than those of our main refiner (\cref{tab:tracker_comparison}), which is trained on our models' own predictions. $^\ddagger$Windowed CoWTracker on CroHD, RoboTAP, and TigDog.
    }
    \label{tab:shared_refiner}
    \small
    \setlength{\tabcolsep}{3.5pt}
    \begin{tabular}{l cccccc c cccccc}
    \toprule
    & \multicolumn{6}{c}{Challenging} && \multicolumn{6}{c}{TAP-Vid} \\
    \cmidrule(lr){2-7}\cmidrule(lr){9-14}
    & \multicolumn{3}{c}{PCK@1} & \multicolumn{3}{c}{$\delta^x_{\mathrm{avg}}$} && \multicolumn{3}{c}{PCK@1} & \multicolumn{3}{c}{$\delta^x_{\mathrm{avg}}$} \\
    \cmidrule(lr){2-4}\cmidrule(lr){5-7}\cmidrule(lr){9-11}\cmidrule(lr){12-14}
    Tracker & raw & refined & $\Delta$ & raw & refined & $\Delta$ && raw & refined & $\Delta$ & raw & refined & $\Delta$ \\
    \midrule
    GenPT & 22.4 & 22.9 & +0.5 & 53.9 & 54.2 & +0.3 && 48.0 & 48.3 & +0.2 & 74.5 & 74.7 & +0.2 \\
    BootsTAPNext & 19.2 & 20.0 & +0.9 & 51.7 & 52.3 & +0.6 && 45.6 & 47.1 & +1.4 & 75.0 & 75.5 & +0.6 \\
    TAPNext++ & 18.7 & 19.9 & +1.2 & 54.0 & 54.9 & +0.8 && 49.4 & 50.3 & +0.9 & 77.1 & 77.5 & +0.4 \\
    CoTracker3 (wind.) & 20.4 & 21.1 & +0.7 & 53.4 & 53.8 & +0.3 && 47.9 & 48.6 & +0.7 & 77.1 & 77.3 & +0.3 \\
    CoTracker3 (off.) & 19.1 & 19.9 & +0.8 & 51.3 & 51.7 & +0.4 && 48.9 & 49.3 & +0.4 & 77.0 & 77.2 & +0.2 \\
    Track-On2 & 21.0 & 21.5 & +0.5 & 53.8 & 54.1 & +0.2 && 46.8 & 47.4 & +0.6 & 77.1 & 77.3 & +0.2 \\
    Track-On-R & 23.2 & 23.5 & +0.3 & 57.5 & 57.6 & +0.1 && 48.8 & 49.1 & +0.3 & 79.1 & 79.2 & +0.1 \\
    AllTracker & 19.1 & 20.4 & +1.2 & 53.8 & 54.5 & +0.6 && 51.4 & 52.3 & +0.9 & 79.3 & 79.8 & +0.5 \\
    CoWTracker$^\ddagger$ & 19.7 & 20.8 & +1.0 & 55.0 & 55.5 & +0.5 && 54.0 & 54.5 & +0.5 & 80.8 & 81.0 & +0.2 \\
    DiTracker & 20.7 & 21.3 & +0.6 & 52.8 & 53.2 & +0.4 && 49.3 & 50.0 & +0.7 & 77.5 & 77.8 & +0.3 \\
    \midrule
    VimoTracker-Wan w/o Refiner & 21.7 & 24.0 & +2.3 & 61.3 & 62.6 & +1.3 && 51.8 & 53.9 & +2.0 & 79.8 & 80.7 & +0.9 \\
    VimoTracker-Cosmos w/o Refiner & 23.2 & 25.3 & +2.0 & 63.3 & 64.4 & +1.1 && 53.7 & 55.1 & +1.4 & 81.7 & 82.2 & +0.6 \\
    \bottomrule
    \end{tabular}
\end{table*}

\section{Backbone Pretraining Analysis}
\label{sec:pretraining}

To isolate the contribution of video pretraining to tracking performance, we adapt the Cosmos-2B backbone with our training recipe starting from three different initializations: random init, from a text-to-image model (Cosmos-Predict2 T2I), and from a video model (Cosmos-Predict2.5).
Both pretrained models come from the same model family, with the same transformer architecture and the same VAE.
We train all three for 20k steps at 256p resolution, equivalent to the first training stage of our main model. The VAE remains pretrained and frozen in all cases. We evaluate the three variants in~\cref{tab:pretraining}. 
Pretraining is essential: from random initialization, the model reaches only 24.5 and 42.5
$\delta^x_{\mathrm{avg}}$ on Challenging and TAP-Vid.
Image pretraining recovers much of the gap (+18.3 and +24.9), presumably because it already provides spatial features
that support appearance-based correspondence.
Video pretraining adds a further 10.6 and 7.0 points, and it helps most on the Challenging benchmarks.
The largest additional gain is on Horse10 (+21.0), where points must be followed through fast articulated motion
and self-occlusion.
This suggests that the temporal priors learned from video generation, beyond spatial appearance features, are what
our direct predictor exploits for tracking.

\begin{table}[!htbp]
    \centering
    \caption{
        \textbf{Effect of backbone pretraining.} To isolate the contribution of video pretraining to tracking performance, we adapt the Cosmos-2B backbone with our training recipe starting from three different initializations: random init, from a text-to-image model (Cosmos-Predict2 T2I), and from a video model (Cosmos-Predict2.5). All variants are trained for 20k steps at 256p resolution with an identical training recipe.
    }
    \label{tab:pretraining}
    \small
    \setlength{\tabcolsep}{5pt}
    \begin{tabular}{@{}ll cc@{}}
        \toprule
        Initialization & Pretraining & Chall. & TAP-Vid \\
        \midrule
        From scratch & -- & 24.5 & 42.5 \\
        Image model & Cosmos-Predict2 T2I & 42.8 & 67.4 \\
        \rowcolor{gray!12}
        Video model & Cosmos-Predict2.5 & \textbf{53.4} & \textbf{74.4} \\
        \bottomrule
    \end{tabular}
\end{table}

\section{Backbone Role Analysis}
\label{sec:backbone_role_full}

\Cref{tab:backbone_role_full} extends \cref{tab:backbone_role} by reporting every method both without and
with local refinement, each with its own refiner, trained on its own coarse predictions with the same recipe
(\cref{subsec:refiner_training}).
Without refinement, direct prediction also outperforms feature extraction within the initial 61-frame window, before
any handover (by 3.2 and 2.3 points on Challenging and TAP-Vid), and its advantage again grows over full sequences (to
5.4 and 6.5 points).
Feature extraction gains most from refinement (2.2 to 3.1 points), but refined direct prediction remains best in every
column.
The DiTracker-style reference already supplies high-resolution matching features through its ResNet branch, which is
why \cref{tab:backbone_role} reports it without refinement; consistent with this, our refiner adds only 0.3 to 1.1
points.

\begin{table}[!htbp]
    \centering
    \caption{
        \textbf{Direct prediction vs.\ feature extraction, with and without refinement.}
        Extended version of \cref{tab:backbone_role} with every method both without and with local refinement.
        Mean $\delta^x_{\mathrm{avg}}$ on clips cut to their first 61 frames
        ($\le$61) and on full clips.
        Ref.: local refinement, with a refiner trained on each method's own predictions.
        $^\dagger$Our DiTracker-style reference
        (\cref{subsec:ditracker_baseline}).
    }
    \label{tab:backbone_role_full}
    \small
    \setlength{\tabcolsep}{5pt}
    \begin{tabular}{@{}lc cc cc@{}}
        \toprule
        & & \multicolumn{2}{c}{Challenging}
            & \multicolumn{2}{c}{TAP-Vid} \\
        \cmidrule(lr){3-4}\cmidrule(lr){5-6}
        Backbone Role & Ref.
            & $\le$61 & Full
            & $\le$61 & Full \\
        \midrule
        \multirow{2}{*}{Feature Extraction} & \ding{55}
            & 65.8 & 55.9 & 83.2 & 73.3 \\
            & \ding{51}
            & 68.5 & 59.0 & 85.4 & 76.3 \\
        \addlinespace
        \multirow{2}{*}{DiTracker$^\dagger$} & \ding{55}
            & 68.2 & 58.2 & 86.3 & 78.5 \\
            & \ding{51}
            & 68.9 & 59.3 & 86.6 & 79.0 \\
        \addlinespace
        \rowcolor{gray!12}
        & \ding{55}
            & 69.0 & 61.3 & 85.5 & 79.8 \\
        \rowcolor{gray!12}
        \multirow{-2}{*}{Direct Prediction} & \ding{51}
            & \textbf{70.8} & \textbf{63.7} & \textbf{86.8} & \textbf{81.5} \\
        \bottomrule
    \end{tabular}
\end{table}

\section{Rollout Training Analysis}
\label{sec:history_ablation}

We train on rollouts over consecutive windows, conditioning each window on the model's own predictions for the
previous one (\cref{sec:method_video}).
Training on the ground-truth tracks of the previous window instead (teacher forcing) would be simpler, but at
inference the history consists of the model's own predictions, including their errors, which a model trained on
ground-truth history never encounters during training.
Moreover, the history carries no information about a point that has been occluded for a long time.
We therefore additionally corrupt the history during training, so that the model learns to recover from erroneous
history, and drop it for some tracks (history dropout), so that it learns to fall back on the appearance anchor.
To isolate both effects, we train the same model with three kinds of history, with identical data and random seeds,
and compare them at the end of the 256$\times$448 training stage (\cref{tab:history_ablation}): the ground truth
(GT), the model's own predictions passed on unchanged (Clean Pred.), and its own predictions with history corruption
and dropout (Corrupted Pred., as in our full model).
At inference, all three models condition on their own predictions.
Training on rollouts accounts for most of the gain: compared to ground-truth history, it improves the Challenging and
TAP-Vid averages by 3.2 and 3.9 $\delta^x_{\mathrm{avg}}$ without refinement (2.3 and 1.8 with refinement), and
EgoPoints by 9.8 (9.0 with refinement).
Corrupting and dropping the history brings a further, smaller improvement on the Challenging and TAP-Vid averages
(+0.7 and +0.4 without, +0.8 and +0.6 with refinement).
The gain is most pronounced on EgoPoints (+3.3 without and +4.0 with refinement), which has by far the longest videos
and frequent, long occlusions, where the model most often has to continue tracks whose history has drifted or no
longer shows the point.

\begin{table}[t]
    \centering
    \caption{
        \textbf{Distillation into TAPNext++.} Average PCK ($\delta^x_{\mathrm{avg}}$, \%) over the
        Challenging (Chall.) and TAP-Vid datasets of Table~\ref{tab:tracker_comparison};
        teacher PCK is shown in gray.
        This extends~\cref{tab:distillation_main} with teacher PCK.
        All students share the released TAPNext++ initialization, training videos, augmentations,
        and fine-tuning recipe; only the pseudo-label teacher changes.
        Fine-tuning details are given in~\cref{subsec:distillation_details}.
        The student architecture is unchanged (195M parameters).
    }
    \label{tab:distillation_avg}
    \small
    \setlength{\tabcolsep}{2pt}
    \resizebox{\columnwidth}{!}{%
    \begin{tabular}{l cc cc}
        \toprule
        & \multicolumn{2}{c}{Student PCK} & \multicolumn{2}{c}{Teacher PCK} \\
        \cmidrule(lr){2-3}\cmidrule(lr){4-5}
        Pseudo-labels from & Chall. & TAP-Vid & Chall. & TAP-Vid \\
        \midrule
        -- (Student baseline) & 54.0 & 77.1 & & \\
        TAPNext++ (Self-Training) & 55.8 & 79.5 & \textcolor{gray}{54.0} & \textcolor{gray}{77.1} \\
        Track-On-R & 56.8 & \underline{81.7} & \textcolor{gray}{57.5} & \textcolor{gray}{79.1} \\
        CoWTracker & 55.9 & 81.2 & \textcolor{gray}{55.0} & \textcolor{gray}{80.8} \\
        \midrule
        VimoTracker-Wan & \underline{58.8} & \underline{81.7} & \textcolor{gray}{63.7} & \textcolor{gray}{81.5} \\
        VimoTracker-Cosmos & \textbf{59.6} & \textbf{81.8} & \textcolor{gray}{65.1} & \textcolor{gray}{82.9} \\
        \multicolumn{1}{l}{\footnotesize\color[RGB]{30,120,60}\quad vs.\ student baseline}
        & \footnotesize{\color[RGB]{30,120,60}$\scriptscriptstyle\blacktriangle$+5.6}
        & \footnotesize{\color[RGB]{30,120,60}$\scriptscriptstyle\blacktriangle$+4.7} & & \\
        \bottomrule
    \end{tabular}}
\end{table}

\begin{table}[!htbp]
    \centering
    \caption{
        \textbf{Training on rollouts reduces error accumulation.}
        Conditioning each window on the model's own predictions for the previous one (Pred.) instead of the ground
        truth (GT) during training accounts for most of the gain, in particular on EgoPoints, which has by far the
        longest videos and frequent, long occlusions.
        Corrupting and dropping this history (Corrupted, as in our full model) instead of passing it on unchanged
        (Clean) brings a further small improvement.
        $\delta^x_{\mathrm{avg}}$ of Wan-1.3B after the 256$\times$448 training stage.
    }
    \label{tab:history_ablation}
    \small
    \setlength{\tabcolsep}{5pt}
    \begin{tabular}{@{}lc ccc@{}}
        \toprule
        History & Refiner & Chall. & TAP-Vid & EgoPoints \\
        \midrule
        \multirow{2}{*}{GT} & \ding{55} & 48.2 & 70.3 & 37.8 \\
            & \ding{51} & 53.6 & 76.3 & 45.0 \\
        \addlinespace
        \multirow{2}{*}{Clean Pred.} & \ding{55} & 51.4 & 74.2 & 47.6 \\
            & \ding{51} & 55.9 & 78.1 & 54.0 \\
        \addlinespace
        \rowcolor{gray!12}
        & \ding{55} & \textbf{52.1} & \textbf{74.6} & \textbf{50.9} \\
        \rowcolor{gray!12}
        \multirow{-2}{*}{Corrupted Pred.} & \ding{51}
            & \textbf{56.7} & \textbf{78.7} & \textbf{58.0} \\
        \bottomrule
    \end{tabular}
\end{table}

\section{Re-detection After Occlusion}
\label{sec:redetection}

\begin{figure}[!htbp]
    \centering
    \includegraphics[width=0.7\linewidth]{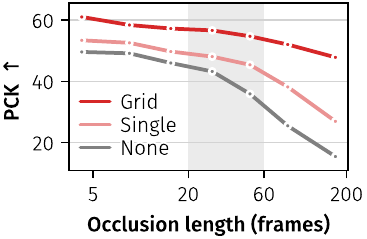}
    \caption{
        \textbf{Re-detection after occlusion.} PCK on the first five visible frames after a point reappears, over
        the length of its occlusion, for occlusions ending 150 to 250 frames after the query (11k occlusions from
        Kinetics, RoboTAP, RGB-Stacking, CroHD and ITTO-MOSE); each point pools one bin of occlusion lengths.
        Shaded: occlusions that may span a window boundary;
        from 60 frames on, every occlusion does. All variants use Wan-1.3B with local refinement.
    }
    \label{fig:redetection}
\end{figure}

We process long videos in windows of 61 frames with stride 40 (\cref{subsec:long_video_details}).
A point that is occluded for at most 20 frames is always visible both before and after the occlusion within a single
window, whereas an occlusion of at least 60 frames always spans a window boundary, so that only the appearance anchor
carries the identity of the query across it.
\Cref{fig:redetection} measures re-detection as the PCK on the first five visible frames after a point reappears,
as a function of the length of the preceding occlusion, for the three anchor variants of \cref{fig:query_anchor}.
Longer occlusions necessarily end later after the query, where PCK is lower regardless of the occlusion.
We therefore keep only occlusions that end 150 to 250 frames after the query, so every bin lies at the same distance
from the query.
Each point in \cref{fig:redetection} pools the occlusions of one length bin (3--6, 6--12, 12--20, 20--40, 40--60,
60--120, and 120--240 frames).
Even after the shortest occlusions (leftmost points), the grid anchor recovers points more reliably than the other
variants, with 61.0 PCK compared with 53.4 for a single token and 49.6 without an anchor.
The gap widens once occlusions may span a window boundary (shaded region and beyond): PCK drops sharply with a single
token and even more without an anchor, while the grid anchor largely preserves it.
After the longest occlusions (rightmost points), the grid anchor still reaches 47.9 PCK, compared with 27.0 for a
single token and 15.5 without an anchor.

\section{Additional Qualitative Samples}
\label{sec:qual_samples}

\begin{figure*}[t]
    \centering
    \includegraphics[width=\textwidth]{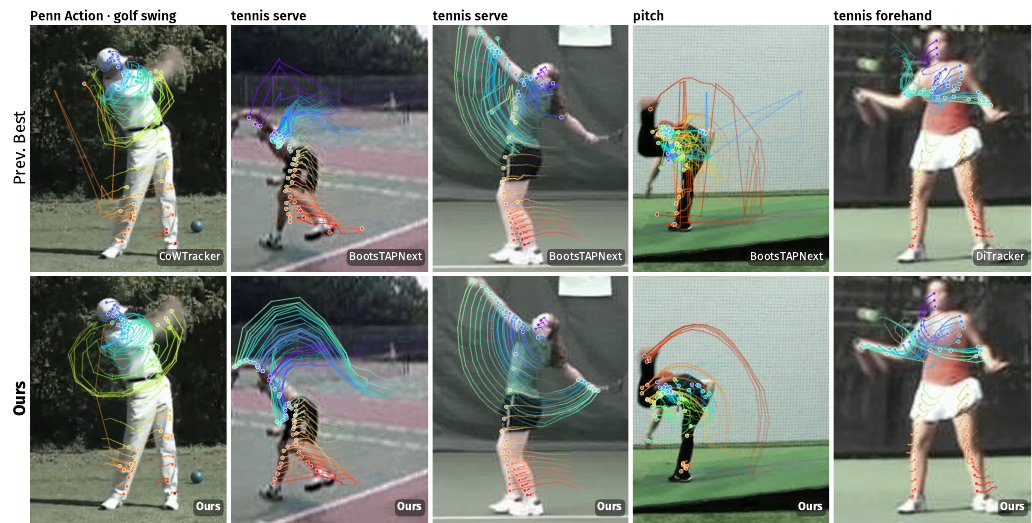}
    \caption{
        \textbf{Tracking fast human motion in sports.}
        Top: the strongest prior tracker on each clip's Penn Action~\cite{zhang2013actemes} category (CoWTracker on golf swing, BootsTAPNext on tennis serve and pitch, DiTracker on tennis forehand); bottom: ours.
        Each person gets 64 query points in the first frame, identical for both trackers and colored from head to feet:
        sampled from a SAM~3~\cite{carion2026sam} person mask for golf swing and pitch, and spread along the arms, legs, torso and head of the first-frame pose annotation (then moved onto the person mask) for the tennis serves and the forehand.
        These queries have no ground truth, so every predicted position is drawn, including those a tracker marks as occluded; trails show the past 20 frames.
        In the serves and the forehand, the baselines leave the arm points behind on the torso or bunched at the head, while ours keep them along the swinging arm.
    }
    \label{fig:qualitative_tracking}
\end{figure*}

\begin{figure*}[t]
    \centering
    \includegraphics[width=\textwidth]{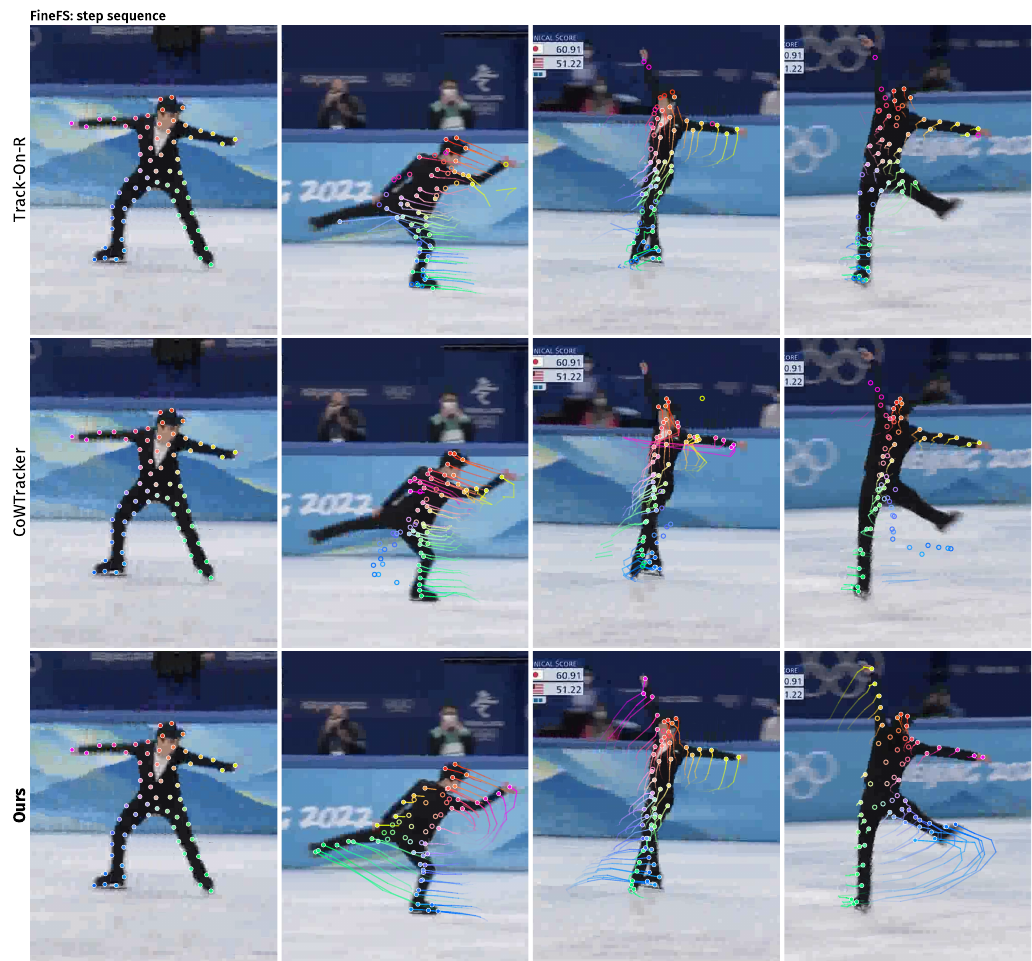}
    \caption{
        \textbf{Tracking a figure skater through a step sequence.}
        Broadcast footage of a men's free skate from FineFS~\cite{ji2023localization}, at frames 0 (query frame), 15, 45 and 112.
        Rows: Track-On-R, CoWTracker (windowed, as for long clips in \cref{tab:tracker_comparison}), ours. The 64 query points are sampled from a SAM~3 person mask in the first frame and are identical for all trackers;
        colors follow a color wheel around the skater's center, so arms and legs get distinct hues.
        Hollow points are predicted occluded; trails show the last 8 frames.
        As the skater swings his free leg, Track-On-R has none left on the raised leg (frame 112) and CoWTracker leaves its points behind on the ice (frames 15 and 112),
        while ours follow the leg through the whole swing.
    }
    \label{fig:skating_steps}
\end{figure*}

\begin{figure*}[t]
    \centering
    \includegraphics[width=\textwidth]{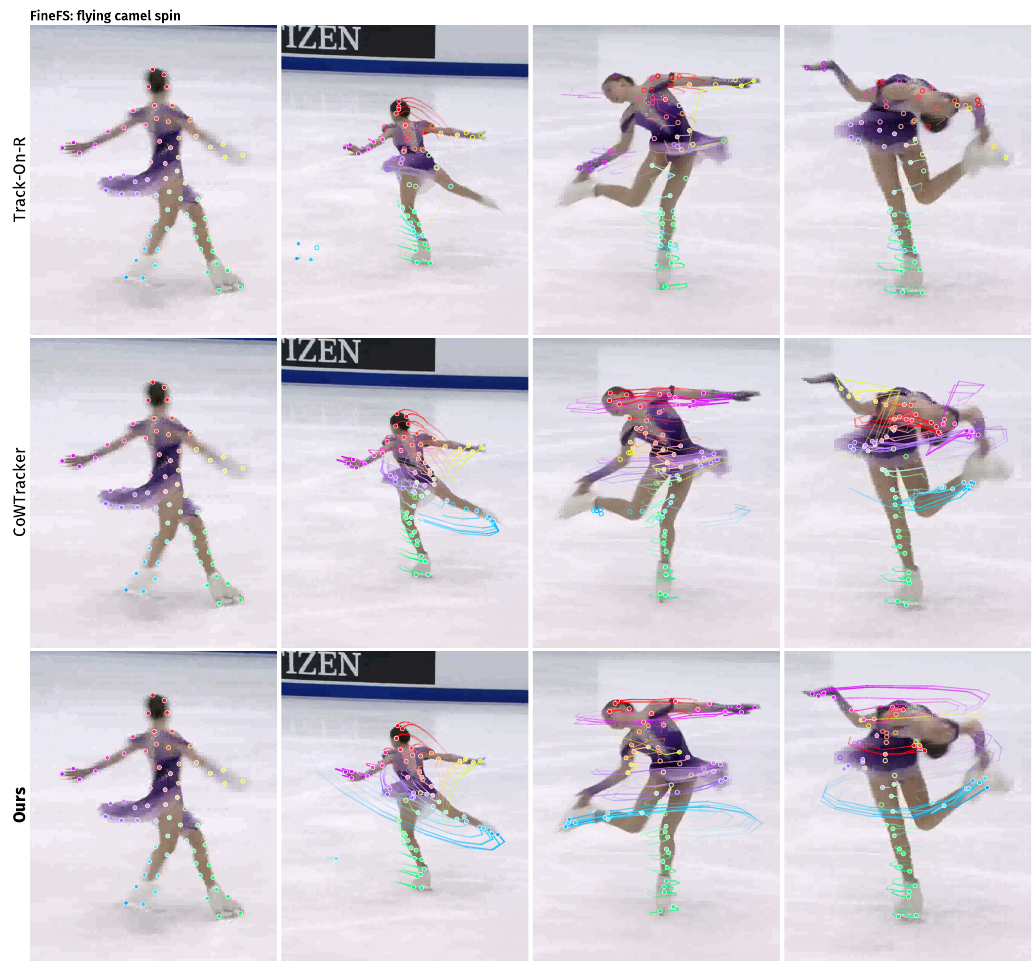}
    \caption{
        \textbf{Tracking a figure skater through a flying camel spin.}
        Broadcast footage of a women's free skate from FineFS~\cite{ji2023localization}, at frames 0 (query frame), 26, 87 and 138; rows, queries and colors as in \cref{fig:skating_steps}.
        Track-On-R strands free-leg points on the ice (frame 26) and has none on the free leg later in the spin; CoWTracker marks the free leg's points occluded and leaves most of them below the leg (frame 87).
        Ours keep the free leg's points (blue) on the leg as it circles around the skater.
    }
    \label{fig:skating_spin}
\end{figure*}

\begin{figure*}[t]
    \centering
    \includegraphics[width=\textwidth]{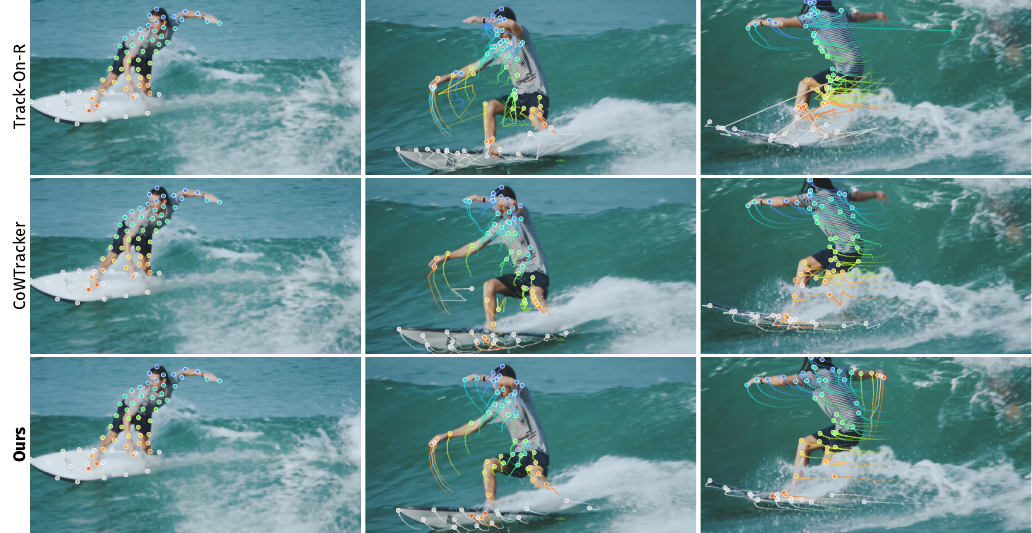}
    \caption{
        \textbf{Tracking a surfer through a turn.} Points queried on the surfer (colored from head to feet) and on the
        board (grey) in the first frame of a Pexels video~\cite{UmiMarch_OpenVideo_2025}, shown at frames 0, 190 and 211 (left to right). Rows as in
        \cref{fig:skating_steps}; trails show the last 9 frames. As the surfer crouches into the spray,
        Track-On-R's trails scribble across the legs and CoWTracker's leg points scatter, while ours keep arms, torso
        and legs coherent.
    }
    \label{fig:qualitative_surf}
\end{figure*}

\begin{figure*}[t]
    \centering
    \includegraphics[width=\textwidth]{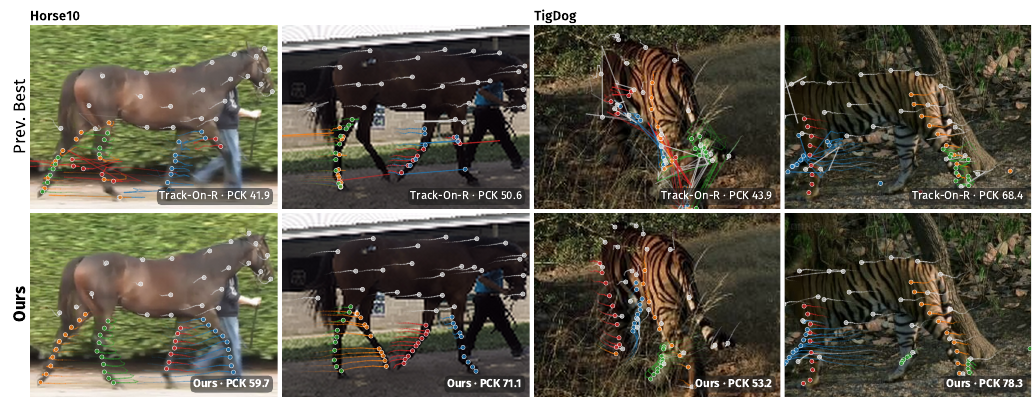}
    \caption{
        \textbf{Tracking legs through the gait cycle on Horse10~\cite{mathis2021pretraining} (left) and TigDog~\cite{del2014recovering, del2015articulated} (right).}
        Top: Track-On-R; bottom: ours. Each leg's points share one color; body and head points are grey.
        Track-On-R confuses the legs: points jump to the opposite leg or stay behind on the ground, mixing colors.
        Ours keeps every leg intact through the stride, for horses and tigers alike.
        Badges give per-video PCK on each dataset's annotated keypoints.
    }
    \label{fig:horse10_gait}
\end{figure*}

\begin{figure*}[t]
    \centering
    \includegraphics[width=\textwidth]{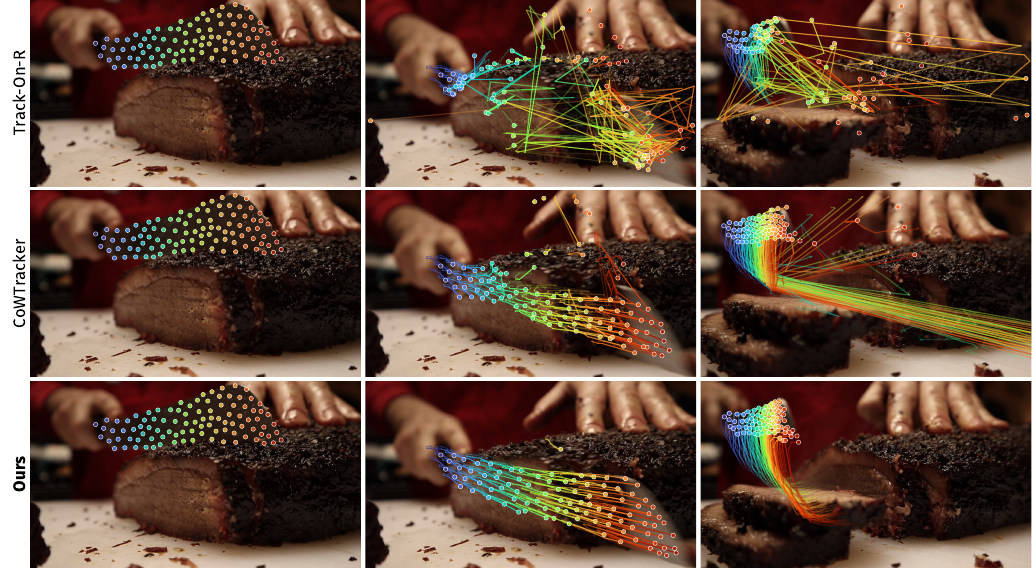}
    \caption{
        \textbf{Tracking a knife through a cut.} Points queried on the blade in the first frame of a Pexels video~\cite{UmiMarch_OpenVideo_2025},
        shown at frames 0, 72 and 305 (left to right). Rows as in \cref{fig:skating_steps}. Points are colored by their horizontal
        position in the first frame; trails show the last 14 frames. While the blade saws through the meat, the
        baselines' points scatter and jump across the frame; ours stay on the blade as it is pulled out.
    }
    \label{fig:qualitative_knife}
\end{figure*}

\begin{figure*}[t]
    \centering
    \includegraphics[width=\textwidth]{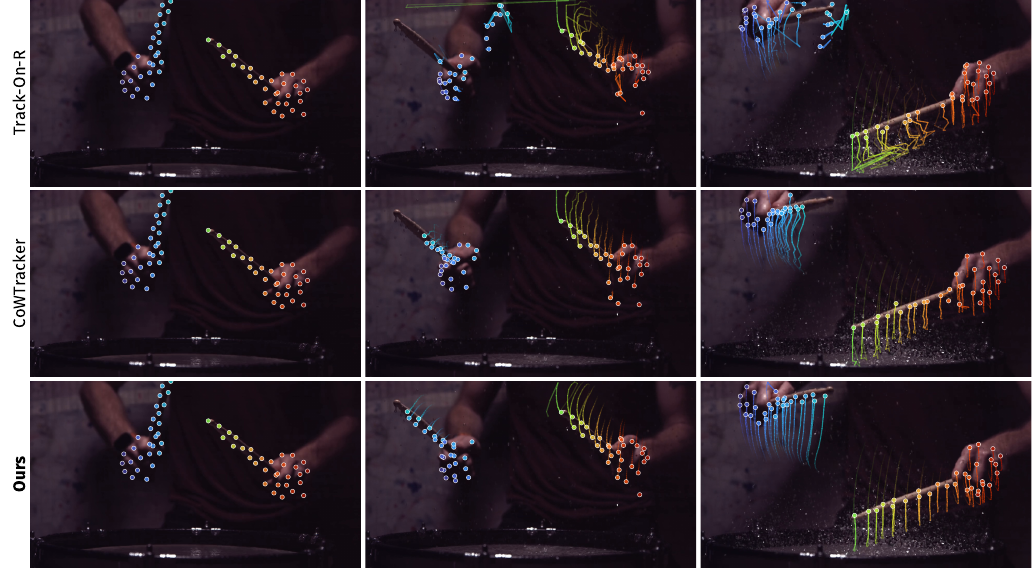}
    \caption{
        \textbf{Tracking drumsticks and hands through splashing water.} Points queried on both sticks and hands in
        the first frame of a 2,406-frame slow-motion Pexels video~\cite{UmiMarch_OpenVideo_2025}, shown at frames 0, 759 and 1366 (left to right).
        Rows as in \cref{fig:skating_steps}; trails show the last 14 frames. Over more than a thousand
        frames of fast strikes, water splashes and motion blur, ours stays on the sticks and fingers, while
        Track-On-R's points on the striking stick jitter and break apart.
    }
    \label{fig:qualitative_drums}
\end{figure*}

\begin{figure*}[t]
    \centering
    \includegraphics[width=\textwidth]{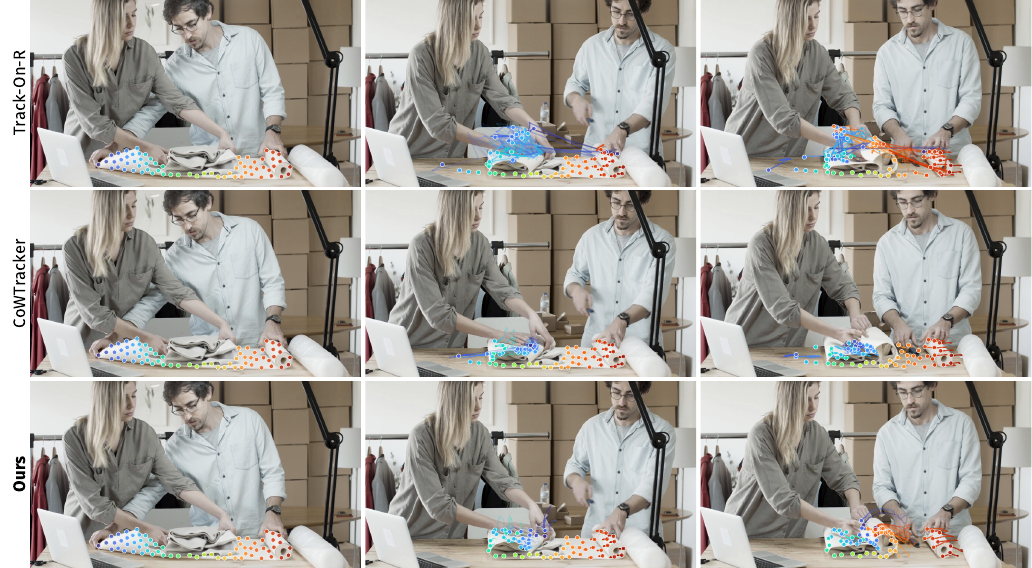}
    \caption{
        \textbf{Tracking wrapping paper as it is cut and folded.} Points queried on the paper sheet and roll in a Pexels video~\cite{UmiMarch_OpenVideo_2025},
        shown at frames 0, 120 and 240 after the query frame (left to right). Rows as in \cref{fig:skating_steps};
        trails show the last 40 frames. Track-On-R jumps between the parcel and the roll and CoWTracker leaves points
        behind on the table, while ours follow the paper onto the wrapped parcel.
    }
    \label{fig:qualitative_wrapping}
\end{figure*}

\begin{figure*}[t]
    \centering
    \includegraphics[width=\textwidth]{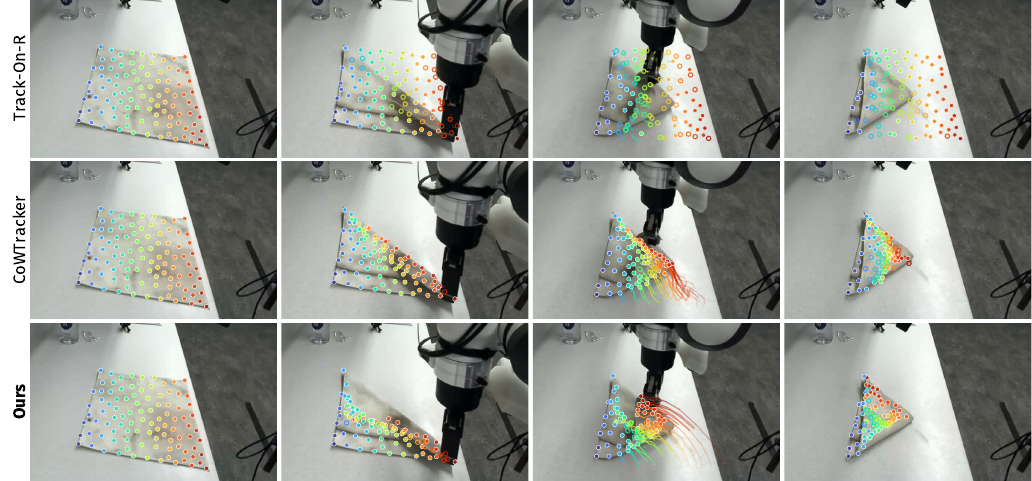}
    \caption{
        \textbf{Tracking a cloth as a robot folds it.} Points queried on a cloth in the first frame of a DROID~\cite{khazatsky2024droid}
        episode in which a robot folds it into a triangle twice, shown at frames 0, 115, 142 and 175 (left to right).
        Rows as in \cref{fig:skating_steps}; points are colored by their horizontal position in the first
        frame, trails show the last 10 frames while a point is predicted visible, and points a tracker predicts as
        occluded are drawn as hollow circles. Track-On-R keeps the right half of its points on the countertop where
        the cloth lay before the fold. CoWTracker and ours both carry these points onto the folded cloth.
        This is the video of the robot panel in \cref{fig:qualitative_main}, shown here over time.
    }
    \label{fig:qualitative_robot_fold}
\end{figure*}

\begin{figure*}[t]
    \centering
    \includegraphics[width=\textwidth]{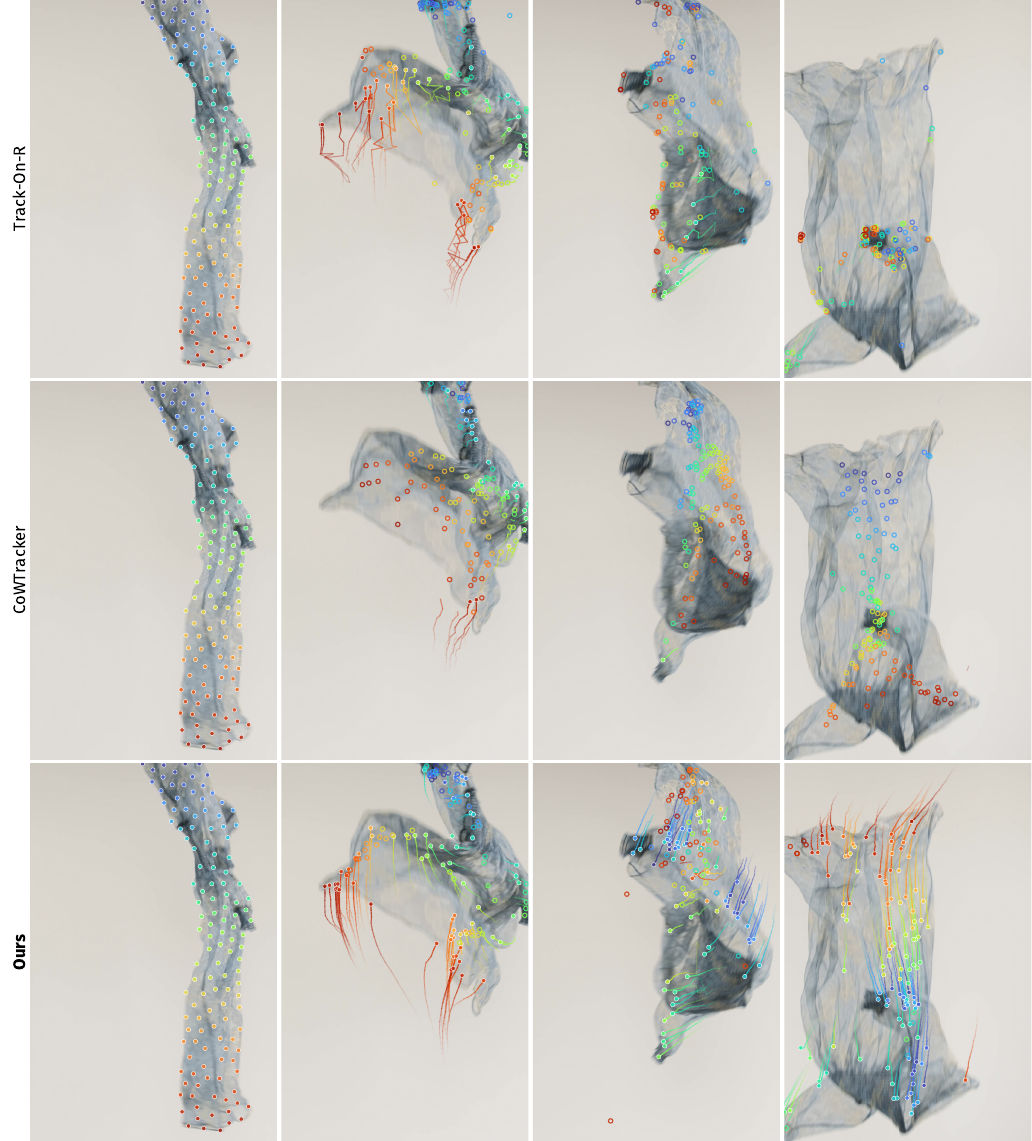}
    \caption{
        \textbf{Tracking a falling cloth.} Points queried on a sheer cloth in the first frame of a Pexels video~\cite{UmiMarch_OpenVideo_2025} as it
        is thrown up, twists and falls, shown at frames 0, 39, 109 and 156 (left to right; each panel is a crop that
        follows the cloth). Rows as in \cref{fig:skating_steps}; points are colored from top to bottom in the
        first frame, and trails show the last 14 frames while a point is predicted visible. Points a tracker predicts
        as occluded are drawn as hollow circles. At frames 109 and 156 both
        baselines predict more than 90\,\% of the points occluded, while ours follows the cloth as one coherent
        surface as it unfolds.
    }
    \label{fig:qualitative_cloth}
\end{figure*}

\begin{figure*}[t]
    \centering
    \includegraphics[width=\textwidth]{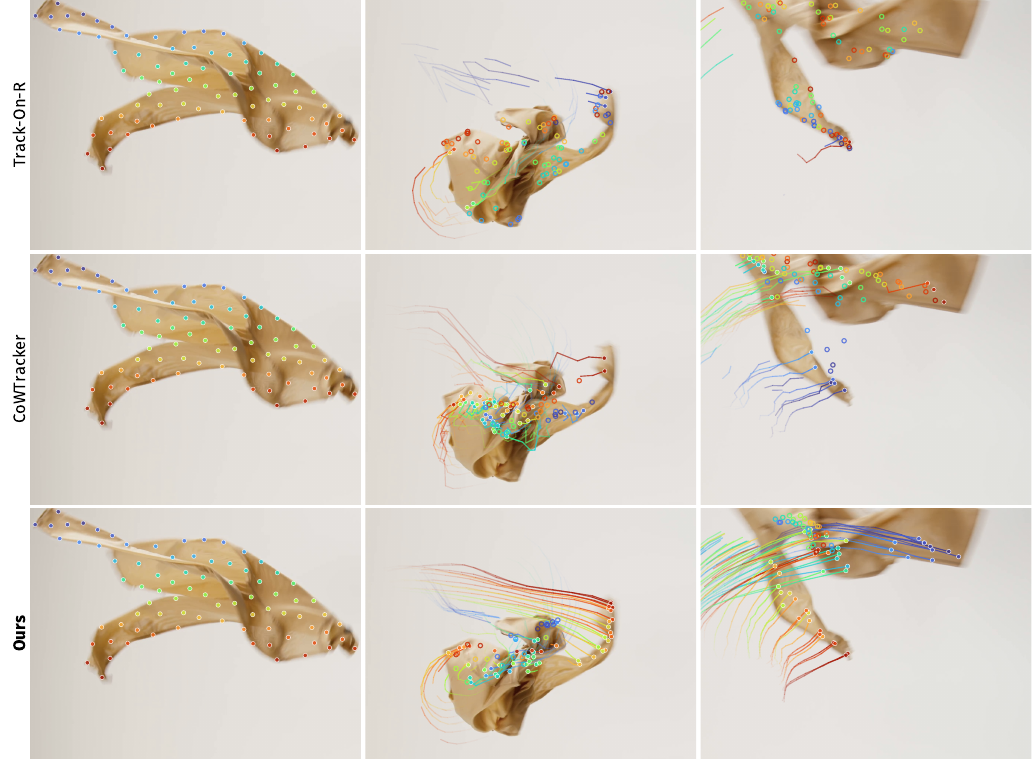}
    \caption{
        \textbf{Tracking a tumbling cloth.} Points queried on a gold cloth in the first frame of a Pexels video~\cite{UmiMarch_OpenVideo_2025} as it
        flies through the air, crumples and unfolds, shown at frames 0, 23 and 45 (left to right; each panel is a crop
        that follows the cloth). Drawing as in \cref{fig:qualitative_cloth}: points are colored from top to
        bottom in the first frame, and predicted-occluded points are hollow circles. Track-On-R predicts more than 90\,\% of the points occluded at frames 23 and 45, and
        CoWTracker's points lose their color order; ours keeps the order on the cloth throughout.
    }
    \label{fig:qualitative_gold_cloth}
\end{figure*}

\begin{figure*}[t]
    \centering
    \includegraphics[width=\textwidth]{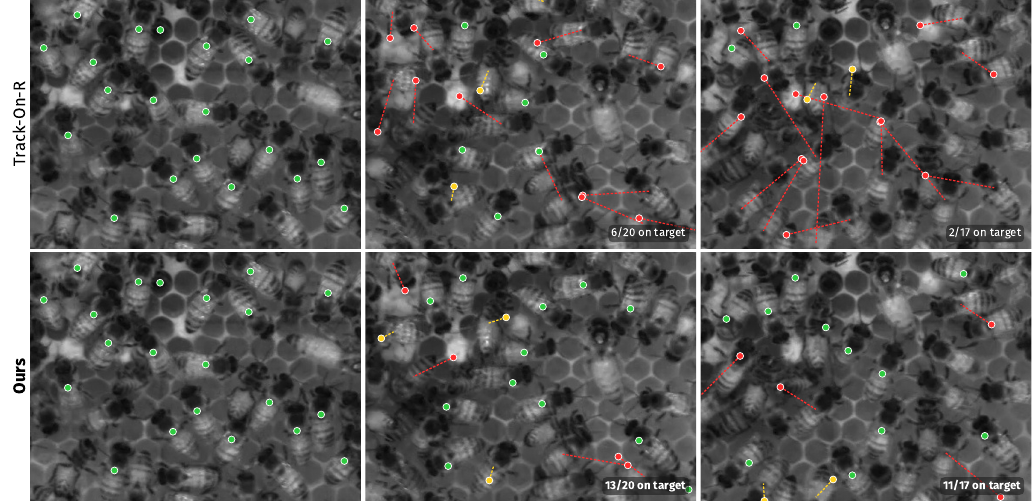}
    \caption{
        \textbf{Tracking individual bees in a honeybee colony~\cite{bozek2021markerless}.} A crop of one recording with ground-truth bee
        trajectories, shown at frames 0, 100 and 200 (0, 10 and 20\,s; left to right). Top: Track-On-R; bottom:
        VimoTracker. Every bee in the crop is queried in the first frame; each point is colored by its
        distance to the true bee position after resizing to $256\times256$ (green ${<}\,4$\,px, yellow 4--8\,px, red
        ${>}\,8$\,px; dashed lines lead to the true position), and badges count the bees within 4\,px. Among hundreds
        of near-identical bees, Track-On-R's points jump to neighbors or drift onto the comb, while ours mostly stay on
        their bee.
    }
    \label{fig:qualitative_bees}
\end{figure*}

We group further qualitative comparisons by the kind of motion they show. Fast articulated motion: sports (\cref{fig:qualitative_tracking}), figure skating
(\cref{fig:skating_steps,fig:skating_spin}), surfing (\cref{fig:qualitative_surf}), and the gait of horses and tigers
(\cref{fig:horse10_gait}).
Hands and tools: a knife cutting through meat (\cref{fig:qualitative_knife}) and drumming in splashing water
(\cref{fig:qualitative_drums}).
Deformable objects: paper that is cut and folded (\cref{fig:qualitative_wrapping}), a cloth folded by a robot
(\cref{fig:qualitative_robot_fold}), and cloths thrown through the air
(\cref{fig:qualitative_cloth,fig:qualitative_gold_cloth}).
Crowded scenes: individual bees in a honeybee colony (\cref{fig:qualitative_bees}).
Across these examples, conventional trackers drift or switch object parts,
while our predictions remain more coherent.

\section{Limitations}
\label{sec:limitations}

Our refiner improves point locations but leaves visibility predictions unchanged.
We did not observe improvements from extending it to predict visibility.
Jointly refining position and visibility remains an open direction.

For queries on very thin structures, we qualitatively observe that the model
sometimes confuses the intended object with the background and follows the wrong point.
We hypothesize that the compressed spatial representation used for query
conditioning contributes to this ambiguity.
Providing higher-resolution query features to the video model could help address
this limitation.

Our video-model trackers have 1.6 to 2.4B parameters and are slower than some conventional trackers
(\cref{fig:throughput}).
Distilling them into a compact student recovers much of their advantage at about $6\times$ the speed, while remaining
more accurate than every prior tracker (\cref{fig:throughput}).

\section{Distillation with Other Teachers}
\label{sec:distillation_appendix}

\Cref{tab:distillation_avg} adds the teachers' own PCK to the comparison of pseudo-label teachers
in~\cref{tab:distillation_main}, in which every teacher supervises the same TAPNext++ student with the same
fine-tuning recipe.
On Challenging, student accuracy follows teacher accuracy: both video-model teachers yield larger gains than
self-training, Track-On-R, or CoWTracker supervision, and Cosmos produces the strongest student in both benchmark
groups.
On TAP-Vid, where the teachers are closer, all teachers except self-training produce students within 0.6 points of
each other (81.2 to 81.8).

\section{Implementation Details}
\label{sec:impl_details}

\subsection{Video Backbone Training}
\label{subsec:backbone_training}

For both Wan and Cosmos, the 256p stage uses $256 \times 448$ frames for 20k steps with global batch size 64.
We continue for 20k steps at $480 \times 832$ with global batch size 128.
We use AdamW with $\beta=(0.9,0.95)$ and weight decay $0.01$.
The learning rate is $10^{-5}$ during the 256p stage, with 300 warmup steps,
and $5\times10^{-6}$ at the start of the 480p stage, decayed to zero with a cosine schedule.
Point Odyssey and Kubric are sampled with equal probability.
Each clip supplies 32 query points sampled from visible tracks: when the first frame has visible points,
we sample query times there with probability $0.8$ and from later visible frames otherwise.
The diffusion timestep is fixed at $1$ in normalized units, with clean video latents and no text conditioning;
the VAE remains frozen while all transformer and tracking-head weights are fine-tuned.
We fine-tune the backbones on GH200 GPUs, using 64 GPUs for the 256p stage and 128 GPUs for the 480p stage. The stages take approximately 6 and 20 hours for Wan, and 9 and 26 hours for Cosmos, respectively.

\subsection{Backbone Role Baselines}
\label{subsec:ditracker_baseline}

\paragraph{Feature extraction baseline.}
To isolate the role of the backbone, we construct a feature
extraction baseline that matches direct prediction in everything but
how tracks are read out of the backbone.
We adapt pretrained Wan2.1-1.3B using the same training data and
40k-step resolution schedule as direct prediction: 20k steps at 256p
followed by 20k steps at 480p
(\cref{subsec:backbone_training}).
We retain all transformer blocks, native temporal compression,
clean video latents, the fixed diffusion timestep, and 61-frame context.
The VAE remains frozen, while the backbone and tracking head are
fine-tuned.
The final video tokens are read out by the
correlation head of CoTracker3, which DiTracker also builds on.
A linear layer maps each token back to the four frames and $2\times2$
latent positions it covers, undoing the temporal compression of the
VAE and the spatial patching of the transformer, which yields one
feature map per frame.
These maps take the feature width and resolution of CoTracker3:
128 channels, bilinearly upsampled from the latent grid (stride 8) to
stride 4.
The head predicts positions and visibility through four iterative
updates, as in CoTracker3 training.
Unlike DiTracker, we add no ResNet branch, so all matching features
come from the video backbone.
Long videos are handled as for direct prediction, with both conditioning
signals carried over to the tracking head.
We train on rollouts over consecutive 61-frame windows with stride 40
from 141-frame clips, interleaved with standalone 61-frame clips.
As its appearance anchor, each query keeps the feature patches sampled
at its query location in the first window containing its query frame,
and the head correlates against this original template in every later
window, so the query appearance remains available after the query frame
has left the window.
As its history, each continuation window starts from the preceding
window's predictions in the 21-frame overlap, i.e., positions and
visibility logits, with frames beyond the overlap repeating the last
overlap prediction.
This history is detached between windows and corrupted and dropped
during training exactly as for direct prediction
(\cref{sec:history_ablation}); a query whose history is dropped starts
at its query position with neutral visibility.
The video backbone remains query-independent: appearance templates and
history enter only the tracking head.
At inference, we use the same window length, stride, and handover,
retaining the earlier window's predictions in the overlap.

\paragraph{DiTracker-style baseline.}
DiTracker$^\dagger$ re-implements the released DiTracker with Wan2.1-1.3B
in place of CogVideoX-2B, so that it shares the backbone of the other
two variants.
\Cref{tab:tracker_comparison} in contrast reports the released model.
Following DiTracker, every frame is VAE-encoded independently, so that
latent frames correspond one-to-one to video frames.
Without temporal compression, a 61-frame clip yields nearly four times
as many latent frames as for direct prediction, which makes this
variant substantially more expensive in training and at inference.
The transformer runs on clean latents in 13-frame chunks, each prepended
with the first frame, at the final timestep of the Wan sampler.
The matching features are the self-attention queries and keys of
layer 15 after normalization and RoPE, the layer DiTracker identifies
for Wan2.1, from four heads (1, 5, 2, and 9) selected by their
zero-shot matching accuracy on 30 DAVIS videos.
Costs are softmax-normalized per head, averaged over heads, and
concatenated with ResNet costs for the CoTracker3 head, with the
release's settings and 128 channels, the head width of Wan.
Blocks after layer 15 are removed, since they cannot affect the output.
Unlike the release, which uses LoRA, we fine-tune the full backbone,
as for our models, with the release's loss and our training data, batch
size, and backbone learning rate.
Each 61-frame training clip spans five chunks, so the head already
learns to combine features computed in separate chunks; at inference,
as in the release, it tracks all queries jointly over the whole clip.

\paragraph{Local refinement.}
We train a separate local refiner for each tracking variant using
its own coarse predictions together with synthetically perturbed
ground-truth tracks, following the same training recipe
(\cref{subsec:refiner_training}).

\subsection{Training Objective}
\label{subsec:training_objective}

We train the video model with an L1 loss on positions, computed in coordinates normalized to $[-1, 1]$, for visible and
occluded points, and a binary cross-entropy (BCE) loss on visibility:
\begin{equation}
    \mathcal{L} = \frac{1}{|\mathcal{M}|} \sum_{(i,t) \in \mathcal{M}} \bigl[ \| \hat{\mathbf{p}}_{i,t} - \mathbf{p}_{i,t} \|_1 + \lambda\, \mathrm{BCE}(\hat{v}_{i,t}, v_{i,t}) \bigr],
\end{equation}
where $\mathcal{M}$ contains all query--frame pairs from the query frame on and $\lambda = 0.05$.

\subsection{Refiner Architecture}
\label{subsec:refiner_architecture}

The refiner operates on frames resized to $256\times444$, and all pixel extents below refer to this resolution.
The encoder $E$ is a six-layer CNN with 64 channels, group normalization and GELU activations, whose second layer has stride 2.
Its pyramid has two levels: the final output at half resolution, and a full-resolution level that adds the upsampled final output to the $1\times1$-projected output of the first layer and applies a further $3\times3$ convolution.
On the full- and half-resolution levels, respectively, query patches are square $7 \times 7$ grids spanning $\pm 3$ and $\pm 8$ pixels around the point, and target patches are $17 \times 17$ grids spanning $\pm 8$ and $\pm 16$ pixels.
The cost volumes of both levels are concatenated and linearly projected to one token per frame and track; the query token is a linear projection of the query patches of both levels.
Tokens receive a learned type embedding, and rotary position embeddings in every attention layer place the query token at offset 0 and each frame token at its offset from the query frame.
The transformer has 6 layers of width 512 with 8 heads, and an MLP head predicts the position update of each frame.
We apply $K=2$ updates in training and at inference, without propagating gradients between them; the position in the query frame stays fixed.

\subsection{Refiner Training}
\label{subsec:refiner_training}

We train a separate refiner for each tracking model, including the feature-extraction baseline, for 20k steps on
windows of 31, 61, 101, or 141 frames cut from 141-frame clips of Point Odyssey and Kubric,
sampled with equal probability, with 32 tracks per clip.
We use AdamW with a constant learning rate of $10^{-4}$ after 300 warmup steps, $\beta=(0.9,0.95)$, weight decay
$0.01$, and global batch size 128.
Half of the coarse tracks are the tracking model's own predictions, rolled out over the full 141 frames, either on the
clean video or on a copy with one degradation (motion blur, low light, downsampling, or H.264 compression); the refiner
sees the frames they were predicted on.
The other half are ground-truth tracks, either unchanged or perturbed by per-frame Gaussian noise, linear drift, or,
following Track-On-R~\cite{aydemir2026real}, smoothed random walks with or without isolated spikes and switches to a
nearby track after an occlusion.
Query frames that lie before the window are passed to the refiner as additional frames that provide the query patch.
The loss is a Huber loss on the positions after every update, over the visible frames from the query frame on.
Since rotary embeddings depend only on frame offsets, the refiner processes each test clip in one pass; refining in
141-frame windows instead gives the same accuracy.
Training each refiner takes approximately 7 hours on 16 GH200 GPUs.

\subsection{Windowed Inference}
\label{subsec:long_video_details}

We use windows of $L = 61$ frames with stride $S = 40$, so consecutive windows overlap by 21 frames.
Queries are processed in chunks of at most 32, reusing the encoded video latents across chunks.
In the overlap, we keep the earlier window's predictions, which the next window receives as history, and append only
the new frames of the next window; its predictions in its last 21 frames in turn supply the history for its successor.
Short final windows are padded to 61 frames by repeating the last frame, and predictions for padded frames are discarded.
For the anchor, we VAE-encode the query frame on its own and cut out the $8 \times 8$ latent crop on the patch grid whose central tokens are closest to the query; the $2 \times 2$ patch embedding turns it into $4 \times 4$ anchor tokens.
They receive the RoPE positions of these video tokens at the query frame's time, a learned type embedding, and the query embedding of their track.
An additional anchor token embeds the $3 \times 3$ latent neighbourhood at the exact query location through an MLP.

\subsection{Throughput Analysis}
\label{subsec:throughput_details}

Tracker runtimes scale differently with clip length and query count; our models, for instance, need one backbone
forward pass per 61-frame window and chunk of 32 queries.
We therefore measure throughput in the actual setting in which the trackers are evaluated: on the six
Challenging datasets (1{,}651 clips, 134k frames), running every clip at its full length with all of its query points.
Median clip lengths range from 55 to 531 frames and median query counts from 13
to 214, so the benchmark covers short and long clips with sparse and dense queries.
We time all trackers on a single NVIDIA H200 GPU with batch size 1, end to end from decoded frames to predicted
tracks, with each tracker's settings from \cref{tab:tracker_comparison_full}.
Each tracker runs in the faster of its official precision and the precision used for
\cref{tab:tracker_comparison_full}, provided this reproduces the table's predictions:
TAPNext++, Track-On2 and Track-On-R in float16, CoTracker3 and GenPT in float32,
and all others in bfloat16.
We report the harmonic mean of per-dataset frames per second, i.e., the inverse
of the average time per frame, weighting each dataset equally as the mean PCK does.
To show its speed on consumer hardware, we additionally time our distilled student on a single RTX~4090 GPU, where it
runs at 79.3~fps on the same suite, the speed we report in the abstract and introduction.

\subsection{Distillation into Faster Trackers}
\label{subsec:distillation_details}

We follow the fine-tuning setup of Track-On-R~\cite{aydemir2026real} on real videos from TAO~\cite{dave2020tao},
OVIS~\cite{qi2022occluded}, and VSPW~\cite{miao2021vspw}, which we slice into non-overlapping 240-frame clips
(61-frame clips for shorter videos).
On these clips, the teacher's refined positions and visibilities replace the ground truth in the student's own
training losses.
To expose the student to longer sequences, every fourth update instead uses 480-frame clips, trained with truncated
backpropagation through time over two 240-frame chunks.
Each update mixes these real clips 50:50 with 61-frame synthetic Kubric videos with ground-truth tracks, with 256
query points per clip; as in Track-On-R, the weight of the synthetic losses decays linearly from 1 to 0 over training,
while that of the real losses grows from 1 to 2.
Starting from the released TAPNext++ checkpoint, we fine-tune all weights for 15k updates with AdamW,
learning rate $3\times10^{-5}$ decayed to zero with a cosine schedule, weight decay $10^{-5}$,
global batch size 32, and gradient clipping at norm 1.
For the teacher comparison in~\cref{tab:distillation_avg}, we keep the student initialization, data,
augmentations, and optimization fixed and vary only the pseudo-label teacher.
We remove the 40 fine-tuning source videos that also appear in our evaluation benchmarks, found by nearest
neighbours of DINOv2 frame embeddings and by video IDs and checked visually: the 37 OVIS videos from which ITTO-MOSE
clips are taken, and three TAO and VSPW videos that show the same footage as Kinetics clips.

\end{document}